\documentclass{article} %
\usepackage{iclr2027_conference,times}
\setcitestyle{numbers,square,citesep={,}} %

\usepackage{amsmath,amsfonts,bm}

\def\eqref#1{equation~\ref{#1}}

\def\1{\bm{1}}

\DeclareMathAlphabet{\mathsfit}{\encodingdefault}{\sfdefault}{m}{sl}
\SetMathAlphabet{\mathsfit}{bold}{\encodingdefault}{\sfdefault}{bx}{n}

\usepackage{hyperref}
\usepackage{url}

\usepackage[utf8]{inputenc}
\usepackage[T1]{fontenc}
\usepackage{microtype}
\usepackage{url}

\usepackage{amsmath}
\usepackage{amsfonts}
\usepackage{nicefrac}
\usepackage{pifont}

\usepackage{graphicx}
\usepackage{booktabs}
\usepackage{multirow}
\usepackage{longtable}
\usepackage{array}
\usepackage{makecell}
\usepackage{fontawesome5} %
\usepackage{enumerate}

\usepackage[dvipsnames, svgnames]{xcolor}

\newcount\myloopcounter
\newcommand{\repeatit}[2][10]{
  \myloopcounter0                %
  \loop\ifnum\myloopcounter < #1 %
  #2
  \advance\myloopcounter by 1
  \repeat                        %
}

\usepackage{float}

\makeatletter
\ifx\c@float@type\

  \newcounter{float@type}
\fi
\makeatother

\usepackage{algorithm}
\usepackage{algpseudocode}

\usepackage{hyperref}
\hypersetup{
    colorlinks=true,
    linkcolor=blue,
    filecolor=magenta,
    urlcolor=cyan,
}

\usepackage{pifont}
\usepackage[table,dvipsnames]{xcolor}
\usepackage{tabularx}
\usepackage{diagbox}

\definecolor{pde1blue}{RGB}{230, 240, 255}
\definecolor{pde2orange}{RGB}{255, 238, 227}
\definecolor{pde3green}{RGB}{232, 245, 233}

\usepackage{array}
\newcolumntype{C}{>{\centering\arraybackslash}p{0.32cm}}

\usepackage{wrapfig}

\usepackage{comment}

\title{MEDAL: Multi-Equation Discovery via Weak-form and Multi-task Learning}

\newcommand{\orcid}[1]{\,\href{https://orcid.org/#1}{\textcolor[HTML]{A6CE39}{\faOrcid}}}

\author{
Afrah Farea\textsuperscript{1}\orcid{0000-0003-4412-5377} \quad
Saiful Khan\textsuperscript{2,*}\orcid{0000-0002-6796-5670} \\
\textsuperscript{1}Department of Engineering Science, University of Oxford, United Kingdom \\
\textsuperscript{2}Science and Technology Facilities Council (STFC), \\
\phantom{\textsuperscript{2}}UK Research and Innovation (UKRI), United Kingdom \\
\textsuperscript{*}Corresponding author: \texttt{saiful.khan@stfc.ac.uk}
}

\definecolor{pdeA}{RGB}{234, 242, 252}  \definecolor{pdeAH}{RGB}{203, 222, 246}
\definecolor{pdeB}{RGB}{253, 240, 230}  \definecolor{pdeBH}{RGB}{248, 214, 189}
\definecolor{pdeC}{RGB}{235, 246, 236}  \definecolor{pdeCH}{RGB}{204, 232, 207}

\newcommand{\tsel}{\textcolor{black!80}{\scalebox{1.35}{$\bullet$}}}                 %
\newcommand{\tspur}{\textcolor{BrickRed}{\scalebox{0.75}{\ding{54}}}}               %
\newcommand{\tmiss}{\textcolor{black!55}{\raisebox{-0.1ex}{\scalebox{1.25}{$\circ$}}}} %
\newcommand{\sparsitytabcolsep}{3pt} %

\iclrfinalcopy %
\begin{document}

\maketitle
\lhead{Preprint} %

\begin{abstract}
Data-driven discovery of governing partial differential equations (PDEs) has traditionally focused on identifying individual equations. However, related physical systems often share governing terms while exhibiting individual mechanisms. We propose MEDAL (Multi-Equation Discovery via weAk-form and multi-task Learning), a hierarchical sparse-regression framework for collective PDE discovery. MEDAL identifies shared structure terms (SST) common to all equations in a collection and individual structure terms (IST) common to tasks within each equation but not globally shared. The framework combines weak-form feature construction with stability selection using a shrinkage-free modified sequential thresholded least squares (MSTLS) solver, followed by pooled least-squares refitting and EBIC-based model refinement. The learned structural masks enable an in-collection/out-of-collection (IOC) test for unseen datasets. We evaluate MEDAL on 36 distinct PDEs spanning single-equation discovery, collective discovery, and IOC testing. Across five collections comprising 21 PDEs, MEDAL achieves the highest mean support $F_1$ score at $20\%$ noise (0.76 versus 0.69, 0.42, and 0.29 for pooled WSINDy, pooled Ensemble-SINDy, and PDE-FIND, respectively) and the lowest coefficient error across all collections at $50\%$ noise. MEDAL produces only five failed forward simulations across 189 test cases, compared with 12, 45, and 110 for the respective baselines. The IOC test correctly classifies all eleven unseen PDEs on clean data and accurately recovers the governing coefficients in nine cases. Extensive ablation studies further assess the contributions of weak-form feature construction, hierarchical support selection, and pooling multiple experimental realizations.
\end{abstract}

\section{Introduction}

Data-driven discovery of governing equations has traditionally focused on identifying a single equation from a given dataset~\cite{brunton:2016:PNAS,rudy:2017:SciAdv}. However, scientific investigations often generate multiple datasets that exhibit underlying physical or structural relationships. Multiple realizations of the same physical system may be obtained under different initial or boundary conditions, providing complementary observations of the same governing equation. Furthermore, different physical systems may be governed by partial differential equations (PDEs) that share common physical mechanisms. Such equations often share terms such as advection, diffusion, and reaction, while differing in terms associated with system-specific mechanisms~\cite{whitham:1974:waves,cross:1993:RMP}. Variations in physical parameters and operating regimes may also change governing coefficients or activate additional physical mechanisms, resulting in partially shared equation structures. These relationships motivate collective equation discovery, in which multiple governing equations are identified jointly by exploiting shared information across datasets while preserving their individual characteristics. Such a collective approach has the potential to improve equation identifiability, robustness to noise, and discovery accuracy, particularly when individual datasets provide limited information.

Conventional sparse-regression approaches typically identify governing equations independently, without explicitly exploiting structural relationships across datasets. In the presence of noise or limited observations, independent discovery may omit true governing terms and include spurious ones~\cite{maddu:2022:PRSA}. When multiple equations share common terms, however, evidence for these terms can be accumulated across datasets, potentially improving their identification and reducing estimation uncertainty~\cite{lounici:2011:AoS}. This motivates a hierarchical discovery strategy in which shared structure terms (SST) are identified at higher levels of the hierarchy, while individual
structure terms (IST) are identified at lower levels. By exploiting collective evidence for shared terms and retaining the flexibility to capture individual equation structures, such a hierarchy can help distinguish genuine physical mechanisms from spurious terms arising from noise or insufficient observations. This differs from both independent discovery, which neglects shared structural information, and fully shared-support discovery, which imposes a common governing structure and may compromise recovery when the underlying equations differ~\cite{obozinski:2010:SC,negahban:2011:IEEE}.

The decomposition of shared and individual structures has been explored in multi-task learning through the dirty model~\cite{Jalali:2010:NIPS}, which decomposes regression coefficients into shared and task-specific components to exploit structural similarities without imposing identical sparsity patterns. In the context of data-driven PDE discovery, existing joint discovery approaches have largely focused on combining multiple realizations of the same governing equation~\cite{rudy:2019:SIADS,schaeffer:2017:arxiv} or identifying equations with a common sparsity pattern across datasets~\cite{Tod:2021:NeurlPS,xu:2026:MCOPDE}. In this work, we develop a hierarchical framework for collective PDE discovery that identifies SST and IST through a selection-based rather than a penalty-based approach. The proposed framework exploits collective evidence to identify shared governing terms while preserving the flexibility to recover individual equation structures. We investigate its robustness to noise and its effectiveness in suppressing spurious terms by comparing it with established equation discovery methods, including WSINDy~\cite{Messenger:2021:JCP}, Ensemble-SINDy~\cite{Fasel:2022:PRS}, and PDE-FIND~\cite{rudy:2017:SciAdv}. Furthermore, the learned shared and individual structural masks provide a representation of the discovered equation collection, enabling assessment of whether an unseen dataset is governed by an equation in this collection.

In this work, we propose MEDAL (Multi-Equation Discovery via weAk-form and multi-task Learning), a hierarchical sparse-regression framework for jointly discovering governing PDEs from multiple datasets. Unlike conventional penalty-based approaches, MEDAL employs a selection-based strategy to identify shared and individual governing structures. The framework accommodates collections of PDEs and provides a means to identify previously unseen realizations of the discovered equations.

Our contributions are as follows.
\begin{enumerate}[(i)]
    \item We formulate the joint discovery of a collection of unknown PDEs as a structured sparse recovery problem, decomposing each equation into shared structure terms (SST) common to all members and individual structure terms (IST) specific to each member.

    \item We develop MEDAL, a joint PDE discovery framework that achieves this decomposition through hierarchical selection rather than penalty-based regularization. The framework combines bootstrap stability selection with a shrinkage-free modified sequential thresholded least squares (MSTLS) inner solver, a cross-group test, and pooled least-squares refitting with extended Bayesian information criterion (EBIC)-based model selection, thereby avoiding the $\ell_1$-induced coefficient shrinkage associated with the classical dirty model.

    \item We use the learned structural masks to construct an in-collection/out-of-collection (IOC) test that classifies unseen datasets and estimates their governing coefficients when the underlying equation belongs to the discovered collection.

    \item We evaluate MEDAL on five PDE collections with 21 canonical equations at three noise level. %
    We further evaluate the IOC test on eleven unseen equations.
\end{enumerate}

Finally, all code and datasets required to reproduce the results of this study will be made publicly available upon acceptance.
\section{Related Work}
\label{sec:related_work_sec}

Sparse-regression methods for equation discovery differ in how they select support and estimate coefficients. Selection-based methods identify governing terms through iterative thresholding and refitting. SINDy~\cite{brunton:2016:PNAS} introduced sequential thresholded least squares, and PDE-FIND~\cite{rudy:2017:SciAdv} extended this approach to PDE discovery through sequential thresholded ridge regression (STRidge), motivated by the challenges of sparse recovery in strongly correlated PDE libraries. WSINDy~\cite{Messenger:2021:JCP} formulates the regression in weak form and employs modified sequential thresholded least squares (MSTLS), with scale-aware thresholding based on dominant-balance bounds and data-driven threshold selection. WeakIdent~\cite{tang:2023:JCP} incorporates narrow-fit and trimming procedures into weak-form discovery, while Ensemble-SINDy~\cite{Fasel:2022:PRS} combines thresholding-based sparse regression with bootstrap aggregation to estimate term inclusion frequencies. Penalty-based methods such as DeepMoD~\cite{both:2021:JCP} instead promote sparsity through $\ell_1$ regularization. Such regularization may introduce coefficient shrinkage and compromise support recovery in the presence of strongly correlated candidate terms. Unregularized thresholded least squares avoids explicit penalty-induced shrinkage by estimating coefficients on selected supports. Appendix~\ref{app:penalty_ablation} compares these two estimation strategies within the proposed framework.

Several approaches exploit common governing structures across multiple datasets or subsets of observations. Schaeffer et al.~\cite{schaeffer:2017:arxiv} employ group sparsity to identify dynamical systems across parameter regimes, while Rudy et al.~\cite{rudy:2019:SIADS} introduce sequential grouped threshold ridge regression (SGTR) to discover parametric PDEs with spatially or temporally varying coefficients, combining group-sparse recovery with thresholding-based support selection. Xu and Zhang~\cite{xu:2021:PRR} similarly investigate PDE discovery with variable coefficients. Multi-DeepMoD~\cite{Tod:2021:NeurlPS} promotes a common governing support across experiments through group-sparsity regularization, whereas Chen et al.~\cite{chen:2021:NatCommun} employ a root-branch physics-informed neural network to discover governing PDEs from observations obtained under different initial and boundary conditions. Parameterized SINDy~\cite{nicolaou:2023:PRR} incorporates physical parameters into the candidate library to identify parameter-dependent dynamics, while MetaPhysiCa~\cite{mouli:2024:ICLR} identifies a common symbolic ODE structure with environment-specific coefficients to improve out-of-distribution forecasting. More recently, MCO-PDE~\cite{xu:2026:MCOPDE} integrates multiple data sources through credibility-weighted aggregation of their coefficient estimates into a global coefficient vector. Although these approaches exploit information across datasets, their formulations primarily target common governing structures or parameter-dependent representations rather than explicitly recovering partially overlapping supports across distinct equations.

The discovery of distinct governing equations has also been investigated in hybrid dynamical systems and regime-dependent dynamics. Mangan et al.~\cite{mangan:2019:PRSA} combine clustering and sparse regression to identify governing equations associated with different dynamical regimes. Similarly, in its application to experimental wave evolution, MCO-PDE~\cite{xu:2026:MCOPDE} partitions observations into distinct physical regimes before discovering their governing equations. Although these strategies accommodate structural differences, the resulting equations are identified separately, without explicitly exploiting governing terms shared across regimes.

MEDAL addresses a setting intermediate between common-structure and regime-specific equation discovery. Given datasets grouped by underlying physical systems, it exploits structural relationships across groups without imposing identical governing supports. Building on the coefficient decomposition of the dirty model~\cite{Jalali:2010:NIPS}, MEDAL identifies SST and IST through hierarchical selection based on empirical term inclusion frequencies rather than coupled sparsity-inducing penalties. This separates structural identification from coefficient estimation and avoids regularization-induced shrinkage in the recovered governing equations. The resulting structural masks also provide a basis for assessing the compatibility of unseen datasets with the discovered equation collection.

\section{Problem Formulation}
\label{sec:problem_formulation}

Given a collection of $K$ datasets $\{\mathbf{U}^{(k)}\}_{k=1}^{K}$, each can be a noisy space-time field such that:
\begin{equation}
\label{eq:pf_data}
U^{(k)}_{i,n} = u^{(k)}(x_i, t_n) + \varepsilon^{(k)}_{i,n},
\end{equation}
\noindent sampled on a grid $\{(x_i, t_n)\}$, where $u^{(k)}$ solves an unknown PDE and $\varepsilon^{(k)}$ is measurement noise. The datasets come with a known group label $g(k) \in \{1, \dots, G\}$; datasets in the same group are experiments on the same physical system under different initial conditions. Thus, group $g$ contains $n_g = |\{k : g(k) = g\}|$ experiments, and $K = \sum_{g} n_g$. Following multi-task learning terminology, we call each dataset $\mathbf{U}^{(k)}$, i.e.\ one experiment with one initial condition, a task, and the set of tasks governed by the same equation a group. The governing equation for each group is unknown.

Let $\{\phi_j\}_{j=1}^{P}$ be a candidate library of differential monomials, such as $u$, $u_x$, $uu_x$, $u_{xx}$, $u^3$. Each group is assumed to obey a sparse linear combination of library terms:
\begin{equation}
\label{eq:pf_model}
\partial_t^{\,q} u^{(k)} = \sum_{j=1}^{P} \xi_j^{(g(k))}\, \phi_j\bigl(u^{(k)}\bigr), \qquad k = 1, \dots, K,
\end{equation}
\noindent with $\|\boldsymbol{\xi}^{(g)}\|_0 \ll P$ and a time order $q$ common to the whole collection. We arrange the coefficients as a matrix $\boldsymbol{\Xi} \in \mathbb{R}^{P \times K}$ with library terms as rows and tasks as columns, $\boldsymbol{\Xi}_{:,k} = \boldsymbol{\xi}^{(g(k))}$.

Recovering $\boldsymbol{\Xi}$ is a multi-task regression problem. Each task $k$ supplies its own linear system $\mathbf{b}^{(k)} \approx \boldsymbol{\Theta}^{(k)} \boldsymbol{\Xi}_{:,k}$, obtained by evaluating the left- and right-hand sides of equation~(\ref{eq:pf_model}) on $\mathbf{U}^{(k)}$, and the $K$ columns of $\boldsymbol{\Xi}$ are estimated jointly so that evidence is shared across tasks. Standard sparse estimators for this problem differ only in the penalty placed on $\boldsymbol{\Xi}$:
\begin{equation}
\label{eq:pf_lasso_glasso}
\min_{\boldsymbol{\Xi}} \sum_{k=1}^{K} \bigl\| \mathbf{b}^{(k)} - \boldsymbol{\Theta}^{(k)} \boldsymbol{\Xi}_{:,k} \bigr\|_2^2 + \lambda\, \mathcal{R}(\boldsymbol{\Xi}),
\qquad
\mathcal{R}_{\text{Lasso}}(\boldsymbol{\Xi}) = \sum_{j=1}^{P} \sum_{k=1}^{K} |\Xi_{jk}|,
\quad
\mathcal{R}_{\text{GL}}(\boldsymbol{\Xi}) = \sum_{j=1}^{P} \|\boldsymbol{\Xi}_{j,:}\|_2 .
\end{equation}
The Lasso ($\ell_1$) penalty acts on individual entries, so the problem splits into $K$ independent fits and nothing links the supports of different tasks, even tasks within the same equation. The group Lasso ($\ell_{2,1}$) penalty acts on entire rows, so a library term is either active in all $K$ tasks or in none, forcing every equation to share one common support. Neither matches the structure of equation~(\ref{eq:pf_model}), which requires identical supports within a group but only partial overlap across groups. Table~\ref{tab:pde_sparsity_full} shows both failure modes on a three-equation example, discussed below.

\begin{table}[t]
\centering
\caption{Illustrative term selection for three target PDEs,
Convection (Conv.): $u_t = uu_x + 0.1\,u_{xx}$,
Kuramoto-Sivashinsky (KS): $u_t = -uu_x - u_{xx} - u_{xxxx}$ and
KdV-Burgers (KdVB): $u_t = uu_x + 0.1\,u_{xx} + 2\,u_{xxx}$, each observed in three independent experiments (columns 1-3).
\tsel: true term selected;
\tspur: spurious term selected;
\tmiss: true term missed. The first four rows are the true terms; the others are decoys.}
\label{tab:pde_sparsity_full}
\providecommand{\sparsitytabcolsep}{3.55pt}%
\setlength{\tabcolsep}{\sparsitytabcolsep}
\renewcommand{\arraystretch}{1.15}
\begin{tabular}{@{}l!{\hspace{7pt}}>{\columncolor{pdeA}}c>{\columncolor{pdeA}}c>{\columncolor{pdeA}}c!{\hspace{1.5pt}}>{\columncolor{pdeB}}c>{\columncolor{pdeB}}c>{\columncolor{pdeB}}c!{\hspace{1.5pt}}>{\columncolor{pdeC}}c>{\columncolor{pdeC}}c>{\columncolor{pdeC}}c!{\hspace{7pt}}>{\columncolor{pdeA}}c>{\columncolor{pdeA}}c>{\columncolor{pdeA}}c!{\hspace{1.5pt}}>{\columncolor{pdeB}}c>{\columncolor{pdeB}}c>{\columncolor{pdeB}}c!{\hspace{1.5pt}}>{\columncolor{pdeC}}c>{\columncolor{pdeC}}c>{\columncolor{pdeC}}c!{\hspace{7pt}}>{\columncolor{pdeA}}c>{\columncolor{pdeA}}c>{\columncolor{pdeA}}c!{\hspace{1.5pt}}>{\columncolor{pdeB}}c>{\columncolor{pdeB}}c>{\columncolor{pdeB}}c!{\hspace{1.5pt}}>{\columncolor{pdeC}}c>{\columncolor{pdeC}}c>{\columncolor{pdeC}}c@{}}
\toprule
 & \multicolumn{9}{c!{\hspace{7pt}}}{\textbf{(a) Desired solution}} & \multicolumn{9}{c!{\hspace{7pt}}}{\textbf{(b) Lasso}} & \multicolumn{9}{c@{}}{\textbf{(c) Group Lasso}} \\
\cmidrule(lr){2-10}\cmidrule(lr){11-19}\cmidrule(lr){20-28}
 & \multicolumn{3}{>{\columncolor{pdeAH}}c!{\hspace{1.5pt}}}{\textbf{Conv.}} & \multicolumn{3}{>{\columncolor{pdeBH}}c!{\hspace{1.5pt}}}{\textbf{KS}} & \multicolumn{3}{>{\columncolor{pdeCH}}c!{\hspace{7pt}}}{\textbf{KdVB}} & \multicolumn{3}{>{\columncolor{pdeAH}}c!{\hspace{1.5pt}}}{\textbf{Conv.}} & \multicolumn{3}{>{\columncolor{pdeBH}}c!{\hspace{1.5pt}}}{\textbf{KS}} & \multicolumn{3}{>{\columncolor{pdeCH}}c!{\hspace{7pt}}}{\textbf{KdVB}} & \multicolumn{3}{>{\columncolor{pdeAH}}c!{\hspace{1.5pt}}}{\textbf{Conv.}} & \multicolumn{3}{>{\columncolor{pdeBH}}c!{\hspace{1.5pt}}}{\textbf{KS}} & \multicolumn{3}{>{\columncolor{pdeCH}}c@{}}{\textbf{KdVB}} \\
\textbf{Term} & \textcolor{black!60}{1} & \textcolor{black!60}{2} & \textcolor{black!60}{3} & \textcolor{black!60}{1} & \textcolor{black!60}{2} & \textcolor{black!60}{3} & \textcolor{black!60}{1} & \textcolor{black!60}{2} & \textcolor{black!60}{3} & \textcolor{black!60}{1} & \textcolor{black!60}{2} & \textcolor{black!60}{3} & \textcolor{black!60}{1} & \textcolor{black!60}{2} & \textcolor{black!60}{3} & \textcolor{black!60}{1} & \textcolor{black!60}{2} & \textcolor{black!60}{3} & \textcolor{black!60}{1} & \textcolor{black!60}{2} & \textcolor{black!60}{3} & \textcolor{black!60}{1} & \textcolor{black!60}{2} & \textcolor{black!60}{3} & \textcolor{black!60}{1} & \textcolor{black!60}{2} & \textcolor{black!60}{3} \\
\midrule
$u_{xx}$   & \tsel  & \tsel  & \tsel  & \tsel  & \tsel  & \tsel  & \tsel  & \tsel  & \tsel  & \tsel  & \tmiss & \tmiss & \tsel  & \tsel  & \tmiss & \tmiss & \tmiss & \tmiss & \tsel  & \tsel  & \tsel  & \tsel  & \tsel  & \tsel  & \tsel  & \tsel  & \tsel  \\
$uu_x$     & \tsel  & \tsel  & \tsel  & \tsel  & \tsel  & \tsel  & \tsel  & \tsel  & \tsel  & \tsel  & \tsel  & \tmiss & \tmiss & \tmiss & \tmiss & \tsel  & \tmiss & \tsel  & \tsel  & \tsel  & \tsel  & \tsel  & \tsel  & \tsel  & \tsel  & \tsel  & \tsel  \\
$u_{xxxx}$ &        &        &        & \tsel  & \tsel  & \tsel  &        &        &        &        &        &        & \tsel  & \tmiss & \tmiss &        &        &        &        &        &        & \tmiss & \tmiss & \tmiss &        &        &        \\
$u_{xxx}$  &        &        &        &        &        &        & \tsel  & \tsel  & \tsel  & \tspur & \tspur & \tspur &        &        &        & \tmiss & \tmiss & \tmiss & \tspur & \tspur & \tspur & \tspur & \tspur & \tspur & \tsel  & \tsel  & \tsel  \\
\addlinespace[2pt]
$u$        &        &        &        &        &        &        &        &        &        &        &        & \tspur &        &        &        &        &        &        &        &        &        &        &        &        &        &        &        \\
$u_x$      &        &        &        &        &        &        &        &        &        &        & \tspur &        &        &        &        &        &        &        &        &        &        &        &        &        &        &        &        \\
$u^2$      &        &        &        &        &        &        &        &        &        &        &        &        &        & \tspur &        &        &        &        &        &        &        &        &        &        &        &        &        \\
$uu_{xx}$  &        &        &        &        &        &        &        &        &        & \tspur &        & \tspur & \tspur &        & \tspur &        &        &        &        &        &        &        &        &        &        &        &        \\
$u^2u_x$   &        &        &        &        &        &        &        &        &        &        &        &        &        &        &        & \tspur &        & \tspur &        &        &        &        &        &        &        &        &        \\
$\vdots$ &  & $\vdots$ &  &  & $\vdots$ &  &  & $\vdots$ &  &  & $\vdots$ &  &  & $\vdots$ &  &  & $\vdots$ &  &  & $\vdots$ &  &  & $\vdots$ &  &  & $\vdots$ &  \\
\bottomrule
\end{tabular}
\end{table}

Given all $K$ datasets, recover for every group $g$ the support $\operatorname{supp}(\boldsymbol{\xi}^{(g)})$ and the values of its nonzero coefficients. The supports are neither independent nor identical. In a collection of physically related systems, they overlap in a common backbone of terms and differ in a few member-specific ones, so the sparsity pattern sought for $\boldsymbol{\Xi}$ is:
\begin{equation}
\label{eq:pf_split}
\boldsymbol{\Xi} = \boldsymbol{\Xi}_{\text{SST}} + \boldsymbol{\Xi}_{\text{IST}},
\end{equation}

\noindent where $\boldsymbol{\Xi}_{\text{SST}}$ is row-sparse, each of its nonzero rows being active in every column, and $\boldsymbol{\Xi}_{\text{IST}}$ is sparse and carries the terms specific to individual groups. Which terms are shared is not known in advance, and the shared set may be empty.

An estimator for this problem must satisfy three requirements. First, it must pool evidence across experiments within each group for all governing terms and across groups for shared terms, allowing terms that are weakly identifiable in individual experiments to be recovered from collective observations. Second, it must remain robust to measurement noise, which may obscure genuine governing terms and introduce spurious ones. Third, it must preserve genuine terms with small coefficients or weak contributions to the observed dynamics. Penalty-based estimators may struggle with the latter requirement because sparsity-inducing penalties such as the $\ell_1$ penalty introduce coefficient shrinkage, potentially eliminating weak but genuine terms and biasing the estimates of retained coefficients. Similarly, thresholding based on a fixed coefficient magnitude may discard genuine terms without accounting for their relative contributions to the governing dynamics.

Once a collection has been discovered, a new dataset $\mathbf{U}^{\ast}$ arrives from a system whose equation is unknown, but whose left-hand side $\partial_t^{\,q} u^{\ast}$ is given. The task is to determine whether $\mathbf{U}^{\ast}$ is governed by a member of the collection, that is, whether the right-hand side of its equation is spanned by a learned group mask $\mathcal{S}_{\text{SST}} \cup \mathcal{S}^{(g)}_{\text{IST}}$ or by the union of the masks, possibly with coefficients different from those of the fitted members. If so, the coefficients of $\mathbf{U}^{\ast}$ are estimated on the matched support; otherwise, $\mathbf{U}^{\ast}$ is declared a non-member. The test should use only the masks returned by Problem~1, without refitting the collection, and it extends naturally to several collections, where it must also decide which collection a member belongs to. Section~\ref{sec:methodology} gives our solution as Algorithm~\ref{alg:in_out_family_test}.

\section{MEDAL (Multi-Equation Discovery via weAk-form and multi-task Learning)}
\label{sec:methodology}

A PDE collection $\mathcal{C}$ is a set of equations indexed by $g = 1, \dots, G$, each of the form:
\begin{equation}
\label{eq:ut_form}
\partial_t^{\,q} u^{(g)} =
\underbrace{\sum_{j \in \mathcal{S}_{\text{SST}}} \xi_j^{(g)} \, \phi_j}_{\text{shared}}
+
\underbrace{\sum_{j \in \mathcal{S}^{(g)}_{\text{IST}}} \xi_j^{(g)} \, \phi_j}_{\text{equation-specific}}
\end{equation}

\noindent where $\{\phi_j\}_{j=1}^{P}$ is a candidate library of the differential operators.  $q$  is the time order such that every equation of $\mathcal{C}$ shares the same $\partial_t^{\,q}$, and only the right-hand side varies with $g$.
Each equation $g$ is a group of $n_g$ tasks (experiments with different initial conditions), and we refer to the library terms $\phi_j$ as features.

\begin{figure}[t]
\centering
\includegraphics[width=\textwidth]{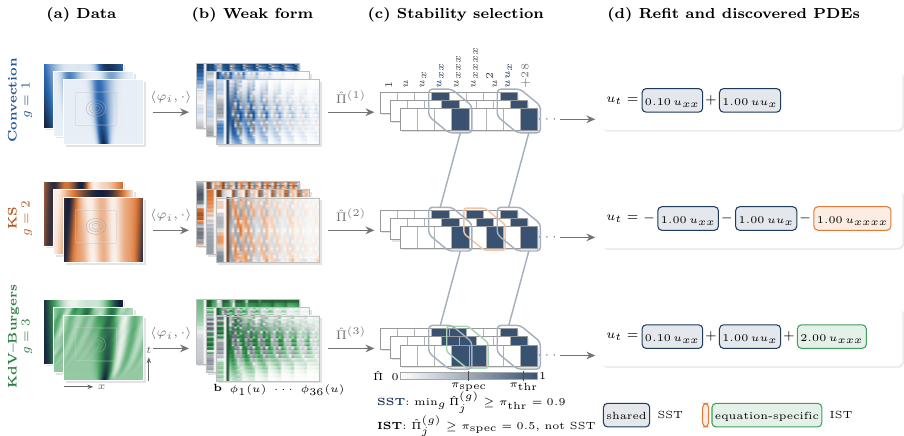}
\caption{Overview of MEDAL on a collection of three equations.
(a)~Each experiment is integrated against localized test functions.
(b)~This gives one weak-form linear system per experiment.
(c)~Stability selection on the systems pooled within each group splits the discovered terms into SST and IST.
(d)~Least-squares refit on each equation's support returns the discovered equations.}
\label{fig:medal_overview}
\end{figure}

The set $\mathcal{S}_{\text{SST}} \subseteq \{1, \dots, P\}$ is the Shared Structure Term (SST) such that
$\mathcal{S}_{\text{SST}} = \bigcap_{g=1}^{G} \operatorname{supp} (\boldsymbol{\xi}^{(g)})$.
The set $\mathcal{S}_{\text{IST}}^{(g)} \subseteq \{1, \dots, P\} \setminus \mathcal{S}_{\text{SST}}$ is the Individual Structure Term (IST) set for group $g$. The coefficients  $\xi_j^{(g)} \in \mathbb{R} \setminus \{0\}$ for all $j \in \mathcal{S}_{\text{SST}} \cup \mathcal{S}^{(g)}_{\text{IST}}$, and $\xi_j^{(g)} = 0$ otherwise.
Figure~\ref{fig:medal_overview} summarizes the pipeline that recovers this decomposition.

\subsection{Weak-form feature construction}
\label{sec:weak_form}
Following~\cite{Messenger:2021:JCP}, every library column and the left-hand side are tested against compactly supported separable test functions $\varphi(x,t) = \psi(x)\,\psi(t)$ with $\psi(s) = (1-s^2)^p$, and all derivatives are moved onto $\varphi$ by integration by parts.
For task $k$, which belongs to group $g(k)$, this yields the linear system $\mathbf{b}^{(k)} = \boldsymbol{\Theta}^{(k)} \boldsymbol{\xi}^{(g(k))}$, where row $i$ collects the weak inner products at query point $i$ and $b^{(k)}_i = (-1)^q \langle \partial_t^{\,q} \varphi_i, u^{(k)}\rangle$, with $q$ the collection's time order from equation~(\ref{eq:ut_form}). Hence, no pointwise derivatives of the source dataset are required, which makes the feature matrices more robust to noise.

The alternative to the weak form is to fit a neural surrogate to the data and differentiate it with automatic differentiation, as in DeepMoD~\cite{both:2021:JCP}. Appendix~\ref{app:siren_ablation} evaluates that variant on clean data and on data with $20\%$ noise, using our proposed model with the surrogate method substituted for the weak form and everything else held fixed.

\subsection{Selection-based sparsity model}
\label{sec:sparsity}
In order to achieve equation~(\ref{eq:ut_form}), we collect the task coefficient vectors into the matrix $\boldsymbol{\Xi} \in \mathbb{R}^{P \times K}$ (library terms $\times$ tasks), with columns $\boldsymbol{\Xi}_{:,k} = \boldsymbol{\xi}^{(g(k))}$ so that tasks of the same group share a column, and decompose it as:
\begin{equation}
    \label{eq:dm_coef_mtx}
    \Xi_{j,k} = [\Xi_{\text{SST}}]_{j,k} + [\Xi_{\text{IST}}]_{j,k},
\end{equation}
\noindent with $\Xi_{\text{SST}}$ for terms shared by every equation, and $\Xi_{\text{IST}}$ for non-shared per-equation terms.
Rather than following penalty-based methods such as~\cite{Jalali:2010:NIPS}, we obtain the SST/IST split at the selection level. The sparsification is done by hard thresholding with refitting (MSTLS). How much sparsity is decided by how often a term is selected across bootstrap resamples (stability selection~\cite{meinshausen:2010:JRS}) instead of by a regularization level. The SST/IST structure is imposed by two thresholds on those selection frequencies after the fits, rather than by two norms in the loss. An ablation against the penalty-based realization (equation~(\ref{eq:reg_loss2}), Appendix~\ref{app:penalty_ablation}), run in the same pipeline, shows that the selection-based variant matches or improves group-level support $F_1$ in every tested setting and is $7$--$39\times$ faster (Table~\ref{tab:ablation}).

For each bootstrap $b = 1,\dots,B$, we subsample half of the weak query points, stack the systems for each group $g$, and solve them with modified sequential-thresholding least squares (MSTLS)~\cite{Messenger:2021:JCP}. Starting from the unrestricted least-squares solution, MSTLS repeatedly removes coefficients that fall outside dominant-balance bounds scaled by $\lambda$ and refits least squares on the remaining terms until the support no longer changes. Each iterate is an ordinary least-squares fit on a support, so no shrinkage is applied at any stage.
Each solve returns a support $S^{(g)}_b \subseteq \{1,\dots,P\}$, and the per-group inclusion probabilities are:
\begin{equation}
    \label{eq:pi}
    \hat{\Pi}^{(g)}_j = \frac{1}{B} \sum_{b=1}^{B} \mathbf{1}\bigl[\, j \in S^{(g)}_b \,\bigr].
\end{equation}

 \noindent  The SST and the IST of the two penalties are recovered as two thresholds on $\hat{\Pi}$:
\begin{equation}
    \label{eq:mask}
    \mathcal{S}_{\text{SST}} = \Bigl\{ j : \min_g \hat{\Pi}^{(g)}_j \ge \pi_{\text{thr}} \Bigr\}, \qquad
    \mathcal{S}^{(g)}_{\text{IST}} = \Bigl\{ j : \hat{\Pi}^{(g)}_j \ge \pi_{\text{spec}} \Bigr\} \setminus \mathcal{S}_{\text{SST}},
\end{equation}
\noindent with a strict shared threshold $\pi_{\text{thr}} = 0.9$ and a permissive specific threshold $\pi_{\text{spec}} = 0.5$.
The asymmetry reflects that claiming a term belongs to every member of the collection is far stronger than assigning it to just one member.

The above selection criterion fixes which terms enter each equation but not their coefficients, since the coefficients seen inside the bootstrap loop come from subsampled data, not the whole data. We therefore re-estimate once the loop is over and the masks of equation~(\ref{eq:mask}) are determined. For each group $g$, we form the mask $M^{(g)} = \mathcal{S}_{\text{SST}} \cup \mathcal{S}^{(g)}_{\text{IST}}$, stack the full-stride weak systems of its tasks, and solve a single ordinary least-squares problem on the masked columns:
\begin{equation}
    \label{eq:sel_loss}
    \hat{\boldsymbol{\Xi}}
    = \arg\min_{\boldsymbol{\Xi} \,:\, \operatorname{supp}(\boldsymbol{\Xi}_{:,k})\, \subseteq\, M^{(g(k))}}
      \; \frac{1}{2}\sum_{k=1}^{K}
      \bigl\| \mathbf{b}^{(k)} - \boldsymbol{\Theta}^{(k)} \boldsymbol{\Xi}_{:,k} \bigr\|_{2}^{2},
    \qquad
    M^{(g)} = \mathcal{S}_{\text{SST}} \cup \mathcal{S}^{(g)}_{\text{IST}},
\end{equation}
\noindent so as not to remove small true coefficients as in penalty-based methods.
However, the mask can still be too large, since a term may be stable in the bootstraps yet redundant in the joint fit, or inherited as an SST from sibling groups. Hence, we propose to prune it by backward elimination under the extended Bayesian information criterion (EBIC)~\cite{chen2008extended}, dropping one term at a time as long as the criterion improves.

In noisy datasets, a genuinely shared term can fall below $\pi_{\text{thr}}$ in a single group because a term with a larger contribution to the LHS in that group can absorb part of its contribution. We therefore relax its unanimity requirement to tolerate a single conflicting group, but only when that group's own data independently supports the term. More specifically, if $\mathcal{W}_j = \{g : \hat{\Pi}^{(g)}_j < \pi_{\text{spec}}\}$ for the conflicting groups, term $j$ is promoted to $\mathcal{S}_{\text{SST}}$ iff:
\begin{align}
    \label{eq:rescue}
    \text{(i)}  &\quad |\mathcal{W}_j| \;\le\; 1
                 \quad\text{and}\quad
                 \frac{1}{G}\sum_{g=1}^{G} \hat{\Pi}^{(g)}_j \;\ge\; 0.5,
                 \notag \\[2pt]
    \text{(ii)} &\quad
                 \frac{\bigl\lVert \hat{\Xi}^{\text{Ridge}}_{j,g} \bigr\rVert_2}
                      {\max_{j'} \bigl\lVert \hat{\Xi}^{\text{Ridge}}_{j',g} \bigr\rVert_2}
                 \;>\; 0.05
                 \quad \text{for every } g \in \mathcal{W}_j .
\end{align}
where $\hat{\Xi}^{\text{Ridge}}_{j,g} \in \mathbb{R}^{n_g}$ collects the ridge coefficients of term $j$ across the $n_g$ tasks of group $g$. The index $j'$ runs over the whole library $\{1,\dots,P\}$, so the denominator is the largest such magnitude in that group.
Condition~(i) ensures that at most one group failed to select the candidate SSI term, and its selection frequency averaged over all groups is at least one half.
Condition~(ii) applies an unrestricted ridge fit of that group on the full library (regularization $10^{-6}$, Table~\ref{tab:ss_hparams}) to ensure that the conflicting group’s own data must still give the term at least $5\%$ of the group's largest coefficient norm.

We report the stability selection paths $\hat{\Pi}(\lambda)$ and the expected false positive (EFP) diagnostic for each run in Appendix~\ref{app:stability_paths}. Appendix~\ref{app:stability_selection} describes the stability selection algorithm in detail.

\subsection{In-Collection, Out-of-Collection (IOC) Test}

Analogous to in-distribution and out-of-distribution testing in machine learning, we introduce an in-collection/out-of-collection (IOC) test to determine whether the governing dynamics of an unseen dataset are consistent with a previously discovered PDE collection. The test uses learned structural masks to assess compatibility and, if accepted, estimates the governing coefficients from the unseen data without repeating the collective discovery procedure.
Algorithm~\ref{alg:in_out_family_test} describes the IOC test for determining whether an unseen PDE belongs to a discovered collection.

The main idea is that an in-collection candidate contains all its terms in one learned mask, so a least-squares fit on that mask leaves a small residual. The test fits the candidate on each member mask and on their union $G_{\cup}$, and accepts any mask with relative residual $r_m < \tau_{\text{cls}}$. Member masks take priority; $G_{\cup}$ is used only if no member mask from any collection under test is accepted. Among accepted masks within a relative tolerance $\delta$ of the lowest residual, the one with the fewest terms is chosen, following parsimony principles. If equal in size, we select the one with the lower residual. This rule is applied within each collection and then across collections.

\begin{algorithm}[H]
\scriptsize
\caption{
\scriptsize
In-Collection, Out-of-Collection (IOC) Test.  Given the learned masks of a collection and a new candidate PDE dataset, determine whether the candidate belongs to the collection and, if so, discover its coefficients.
}
\begin{algorithmic}[1]
    \Require Learned collection: library terms $\{\phi_j\}_{j=1}^{P}$, member group masks $\mathcal{G} = \{G_1, \dots, G_M\}$ with column index sets $\mathcal{I}_m \subseteq \{1,\dots,P\}$; the union mask $G_{\cup}$ with $\mathcal{I}_{\cup} = \bigcup_{m} \mathcal{I}_m = \mathcal{S}_{\text{SST}} \cup \bigcup_g \mathcal{S}^{(g)}_{\text{IST}}$
    \Require Candidate PDE dataset: trajectories $u^{(k)}(x,t)$, $k = 1, \dots, n$, from different initial conditions on $x \in \mathbb{R}^{n_x}$ and $t \in \mathbb{R}^{n_t}$; the time order $q$ of the left-hand side is given and equals the collection's
    \Require Classification threshold $\tau_{\text{cls}} > 0$, tolerance $\delta > 0$, ridge parameter $\lambda_{\text{R}} \geq 0$ ($\lambda_{\text{R}} = 0$ in all experiments)
    \Ensure Classification $\in \{\textsc{Member}, \textsc{Non-member}\}$, matched mask $G^*$ (if a member, a member mask or $G_{\cup}$), discovered coefficients $\mathbf{c}^*$

    \Statex
    \State \textbf{Step 1: Assemble the candidate terms}
    \State Place test functions $\varphi_i(x,t) = \psi(x)\psi(t)$ on the grid (collection's weak-form settings)
    \State $\mathbf{d} \gets \bigl[(-1)^q \langle \partial_t^{\,q} \varphi_i,\, u^{(k)} \rangle\bigr]_{(i,k)} \in \mathbb{R}^{N}$ \Comment{Weak LHS, rows of all $n$ trajectories stacked}
    \State $\boldsymbol{\Theta} \gets \bigl[\langle \varphi_i,\, \phi_j(u^{(k)}) \rangle\bigr]_{(i,k),\,j} \in \mathbb{R}^{N \times P}$ \Comment{Weak library matrix, built as in the collection's fit}

    \Statex
    \State \textbf{Step 2: Least-squares fit per mask}
    \For{$m \in \{1, \dots, M, \cup\}$} \Comment{the $M$ member masks and the union mask $G_{\cup}$}
        \State $\boldsymbol{\Theta}_m \gets \boldsymbol{\Theta}[:, \mathcal{I}_m] \in \mathbb{R}^{N \times |\mathcal{I}_m|}$ \Comment{Select columns for mask $G_m$}
        \State $\mathbf{c}_m \gets \arg\min_{\mathbf{c}} \| \mathbf{d} - \boldsymbol{\Theta}_m \mathbf{c} \|_2^2 + \lambda_{\text{R}} \| \mathbf{c} \|_2^2$ \Comment{Least squares; ridge if $\lambda_{\text{R}} > 0$}
        \State $r_m \gets \dfrac{\| \mathbf{d} - \boldsymbol{\Theta}_m \, \mathbf{c}_m \|}{\| \mathbf{d} \|}$ \Comment{Relative residual}
    \EndFor

    \Statex
    \State \textbf{Step 3: Classification with member priority}
    \State $\mathcal{A} \gets \{ m : r_m < \tau_{\text{cls}} \}$ \Comment{Masks that classify the candidate as \textsc{Member}}
    \If{$\mathcal{A} \cap \{1, \dots, M\} \neq \emptyset$ in any collection under test}
        \State $\mathcal{A} \gets \mathcal{A} \setminus \{\cup\}$ \Comment{$G_{\cup}$ is a fallback tier}
    \EndIf
    \If{$\mathcal{A} = \emptyset$}
        \State \Return \textsc{Non-member} \Comment{No remaining mask classifies the candidate as \textsc{Member}}
    \Else
        \State $r_{\min} \gets \min_{m \in \mathcal{A}} r_m$
        \State $\mathcal{C} \gets \left\{ m \in \mathcal{A} : \dfrac{r_m - r_{\min}}{r_{\min}} \leq \delta \right\}$ \Comment{Masks within tolerance of the best}
        \State $m^* \gets \arg\min_{m \in \mathcal{C}} \left( |\mathcal{I}_m|,\; r_m \right)$ \Comment{Fewest terms, then lowest residual}
        \State \Return \textsc{Member}, matched mask $G^* = G_{m^*}$, coefficients $\mathbf{c}^* = \mathbf{c}_{m^*}$
    \EndIf

\end{algorithmic}
\label{alg:in_out_family_test}
\end{algorithm}

\subsection{Evaluation Metrics}
\label{sec:evaluation_metrics}
We define the Mean Relative Simulation Error (MRSE) as:
\begin{equation}
    e_{m} = \frac{1}{|\mathcal{D}^{\text{test}}|}\sum\limits_{i=1}^{|\mathcal{D}^{\text{test}}|} e_{im}
\end{equation}
\noindent where $ e_{im} = \frac{\bigl\lVert \mathrm{simulate}(f_i;\, \mathcal{D}_i^{\text{test}}) - \mathcal{D}_i^{\text{test}} \bigr\rVert_2}{\bigl\lVert \mathcal{D}_i^{\text{test}} \bigr\rVert_2}$, $f_i$ is the symbolic PDE recovered by model $M_m$ on task $i$ and $\mathrm{simulate}(f_i;\, \mathcal{D}_i^{\text{test}})$ is its forward solution evaluated under different initial conditions of $\mathcal{D}_i^{\text{test}}$.

A test case is classified as a failure if the forward simulation of the discovered equation diverges (produces a non-finite solution) or if $e_{im} > 0.9$. The total number of failed cases is reported as $F_n$. Failed cases are excluded from the reported mean$\pm$std of the simulation error to prevent large errors from dominating the statistics. The MRSE and $F_n$ should therefore be interpreted jointly. Both metrics evaluate the discovered equations against the test data $\mathcal{D}^{\text{test}}$ without requiring knowledge of the reference governing equations. In contrast, the following two metrics require knowledge of the true governing equations, as available in the synthetic benchmarks considered in this study, and are generally unavailable in practical equation discovery problems.

To assess structural identification independently, we report the support recovery $F_1$ between the discovered and reference equations as follows:
\begin{equation}
    F_1 = \frac{1}{|\mathcal{D}^{\text{test}}|}
    \sum\limits_{i=1}^{|\mathcal{D}^{\text{test}}|}
    \frac{2\,\bigl|S^{\text{true}}_i \cap S^{\text{disc}}_i\bigr|}
         {\bigl|S^{\text{true}}_i\bigr| + \bigl|S^{\text{disc}}_i\bigr|},
\end{equation}
\noindent where $S^{\text{true}}_i$ and $S^{\text{disc}}_i$ denote the sets of library terms with non-negligible coefficients in the reference and discovered PDEs, respectively. The $F_1$ score is computed over all tasks, including those with failed forward simulations, because accurate support recovery is necessary for exact equation identification but is not sufficient to ensure accurate forward simulation.

To quantify coefficient accuracy with support recovery, we report the mean relative coefficient error $E_2$:
\begin{equation}
    E_2 = \frac{1}{|\mathcal{D}^{\text{test}}|}
    \sum\limits_{i=1}^{|\mathcal{D}^{\text{test}}|}
    \frac{\bigl\lVert \mathbf{c}^{\text{true}}_i - \mathbf{c}^{\text{disc}}_i \bigr\rVert_2}
         {\bigl\lVert \mathbf{c}^{\text{true}}_i \bigr\rVert_2},
\end{equation}
\noindent where $\mathbf{c}^{\text{true}}_i$ and $\mathbf{c}^{\text{disc}}_i$ are the coefficient vectors of the reference and discovered equations, assembled over the union of their supports $S^{\text{true}}_i \cup S^{\text{disc}}_i$ (a term absent from an equation has coefficient zero). Like $F_1$, $E_2$ is computed over all tasks, including
failed simulations.

Finally, we report the total average time $\overline{\text{TT}}$ (in seconds) and the peak process resident set size $\overline{\text{PRSS}}$ (in MB) as computational cost metrics for each trained model, measuring the wall-clock time and memory footprint of the derivation-and-regression pipeline, respectively. Both metrics are measured on the same machine for all methods, with each method running in its own single-threaded process.

\section{Experimental Results}
\label{sec:multi_eq}

\subsection{Experimental setup}
\label{sec:experiments}

 We evaluate five PDE collections spanning 21 canonical equations, chosen at random provided the left-hand side (time derivative) is the same. The NAD (Nonlinear Advection-Diffusion) collection contains three first-order-in-time equations that share $\mathcal{S}_{\text{SST}} = \{u_{xx}, uu_x\}$ (Table~\ref{tab:families}). The AC (Allen-Cahn) collection contains four first-order-in-time reaction-diffusion equations built around the Allen-Cahn bistable nonlinearity, sharing $\mathcal{S}_{\text{SST}} = \{u_{xx}, u, u^3\}$. The remaining three collections are second-order-in-time ($u_{tt}$ on the left-hand side) and are drawn from a 20-equation pool spanning four derivative-order/polynomial-degree regimes. This included WEB (Wave-Euler-Bernoulli, 5 equations, empty true SST by construction), DAB (Dispersive-Anharmonic-Beam, 4 equations, true SST $\{u_{xx}\}$), and VAN (Viscoelastic-Anharmonic-Null, 5 equations, empty true SST).

Table~\ref{tab:families} lists all collections along with their equations. Each equation contributes three experiments (tasks) with different initial conditions ($63$ tasks in total).
The benchmark equations are selected to span a diverse range of linear and nonlinear operator structures relevant to PDE discovery. While many of these equations are inspired by classical wave, beam, Klein-Gordon, or telegraph equations, they are intended as controlled synthetic benchmarks rather than exact physical models.

\begin{table}[htb]
\centering
\scriptsize
\renewcommand{\arraystretch}{1.05}
\setlength{\tabcolsep}{3.5pt}
\caption{The PDE collections. SST set is empty for WEB and VAN.
NAD and AC are first-order in time ($u_t$); the rest are second-order ($u_{tt}$).}
\label{tab:families}
\begin{tabular}{@{}l l l l@{}}
\toprule
\textbf{Collection \{SST\}} & \textbf{Equation}(Abbreviation) & \textbf{Form} & \textbf{ISTs} \\
\midrule
\multirow{3}{*}{\makecell[l]{NAD\\ $\{u_{xx},\, uu_x\}$}}
 & Convection & $u_t = u\,u_x + 0.1\,u_{xx}$ & - \\
 & Kuramoto-Sivashinsky (KS) & $u_t = -u\,u_x - u_{xx} - u_{xxxx}$ & $u_{xxxx}$ \\
 & KdV-Burgers (KdVB) & $u_t = u\,u_x + 0.1\,u_{xx} + 2\,u_{xxx}$ & $u_{xxx}$ \\
\midrule
\multirow{4}{*}{\makecell[l]{AC\\ $\{u_{xx},\, u,\, u^3\}$}}
 & Allen-Cahn (AC) & $u_t = 0.01\,u_{xx} + u - u^3$ & - \\
 & Allen-Cahn w/ advection (ACA) & $u_t = 0.25\,u_{xx} + u - u^3 - u_x$ & $u_x$ \\
 & Burgers-Huxley (BH) & $u_t = u_{xx} - u\,u_x + u(1-u)(u+0.5)$ & $uu_x,\ u^2$ \\
 & Swift-Hohenberg (SH) & $u_t = -2\,u_{xx} - 0.7\,u - u^3 - u_{xxxx}$ & $u_{xxxx}$ \\
\midrule
\multirow{4}{*}{\makecell[l]{DAB\\ $\{u_{xx}\}$}}
 & Convective damped wave (CDW) & $u_{tt} = c^2 u_{xx} - \gamma u_t - \lambda\, u u_x$ & $u_t,\ uu_x$ \\
 & $\phi^4$ Klein-Gordon (Phi4) & $u_{tt} = c^2 u_{xx} - \gamma u_t + a u - b u^3 - \lambda\, u u_x$ & $u_t,\ uu_x,\ u,\ u^3$ \\
 & Quartic-gradient wave (QGW) & $u_{tt} = c^2 u_{xx} - \delta\, u_x^4$ & $u_x^4$ \\
 & Dispersive-squared wave (TDisp) & $u_{tt} = c^2 u_{xx} - \mu u_t + g\, (u_{xxx})^2$ & $u_t,\ u_{xxx}^2$ \\
\midrule
\multirow{5}{*}{\makecell[l]{WEB\\ $\emptyset$}}
 & Cubic-stiffness wave (CSW) & $u_{tt} = (c^2 + \alpha u^3)\,u_{xx}$ & $u_{xx},\ u^3 u_{xx}$ \\
 & Quartic-flux damped wave (QDW4) & $u_{tt} = c^2 u_{xx} - \gamma u_t - b\,u^3 u_x$ & $u_{xx},\ u_t,\ u^3 u_x$ \\
 & Stiffness-modulated beam (Beam) & $u_{tt} = -(\kappa + \alpha u)\,u_{xxxx}$ & $u_{xxxx},\ u\,u_{xxxx}$ \\
 & Quartic-damped rod (QRL4) & $u_{tt} = -\kappa u_{xxxx} + c^2 u_{xx} - b\,u^4 u_t$ & $u_{xx},\ u_{xxxx},\ u^4 u_t$ \\
 & Beam on quintic foundation (QFB5) & $u_{tt} = -\kappa u_{xxxx} - k_1 u - k_5 u^5$ & $u_{xxxx},\ u,\ u^5$ \\
\midrule
\multirow{5}{*}{\makecell[l]{VAN\\ $\emptyset$}}
 & Null-quadratic wave (NullQ) & $u_{tt} = c^2 u_{xx} + g\,[(u_{xt})^2 - (u_{xx})^2]$ & $u_{xx},\ u_{xt}^2,\ u_{xx}^2$ \\
 & Quartic-flux convective wave (QCW) & $u_{tt} = c^2 u_{xx} - \gamma u_t - \lambda\, u^4 u_x$ & $u_{xx},\ u_t,\ u^4 u_x$ \\
 & Cubic-foundation beam (CFB) & $u_{tt} = -\kappa u_{xxxx} - k_1 u - k_3 u^3$ & $u_{xxxx},\ u,\ u^3$ \\
 & Kelvin-Voigt wave (KV) & $u_{tt} = c^2 u_{xx} + d\, u_{xxt} - \mu u_t - b\, u^2 u_t$ & $u_{xx},\ u_t,\ u_{xxt},\ u^2 u_t$ \\
 & Quintic Kelvin-Voigt wave (QKV5) & $u_{tt} = c^2 u_{xx} + d\, u_{xxt} - \mu u_t - d_5\, u^5$ & $u_{xx},\ u_t,\ u_{xxt},\ u^5$ \\
\bottomrule
\end{tabular}
\end{table}

We compare MEDAL with WSINDy~\cite{Messenger:2021:JCP}, Ensemble-SINDy~\cite{Fasel:2022:PRS}, and PDE-FIND~\cite{rudy:2017:SciAdv}, using the settings recommended by their respective authors, with further implementation details provided in Appendix~\ref{app:baseline_exp_settings}. For the WSINDy and Ensemble-SINDy, data from three different initial conditions for each equation are pooled into a single weak-form regression system. This ensures a fair comparison with MEDAL. PDE-FIND follows its original per-task protocol, in which the strong-form regression system is constructed and fitted separately for each task. For completeness, Appendix~\ref{app:per_task} reports the performance of WSINDy and Ensemble-SINDy under both individual and pooled experimental settings. Results show that pooling improves the mean support recovery $F_1$ of WSINDy and Ensemble-SINDy by $0.06$ and $0.07$, respectively, on clean data, and by $0.30$ and $0.18$, respectively, at $20\%$ noise. These improvements motivate the pooled baselines in Table~\ref{tab:main_results}. All methods are evaluated on clean data and data corrupted by Gaussian noise at levels of $20\%$ and $50\%$. %

\begin{table}[t]
\centering
\scriptsize
\renewcommand{\arraystretch}{0.95}
\setlength{\tabcolsep}{1.5pt}
\caption{Discovery on the five collections at three noise settings. WSINDy and E-SINDy are pooled, with one fit per equation on its three initial conditions stacked. Per collection and noise setting, \textbf{bold} marks the lowest $F_n$ and, among methods that achieve it, the best $F_1$, $E_2$, and MRSE. MRSE is computed over non-failed cases only and must be read together with $F_n$.}
\label{tab:main_results}
\begin{tabular}{@{}lcccc cccc cccc@{}}
\toprule
& \multicolumn{4}{c}{\textbf{Clean}} & \multicolumn{4}{c}{\textbf{20\% noise}} & \multicolumn{4}{c}{\textbf{50\% noise}} \\
\cmidrule(lr){2-5}\cmidrule(lr){6-9}\cmidrule(lr){10-13}
\textbf{Method} & $F_1\!\uparrow$ & $E_2\!\downarrow$ & MRSE$\downarrow$ & $F_n\!\downarrow$ & $F_1\!\uparrow$ & $E_2\!\downarrow$ & MRSE$\downarrow$ & $F_n\!\downarrow$ & $F_1\!\uparrow$ & $E_2\!\downarrow$ & MRSE$\downarrow$ & $F_n\!\downarrow$ \\
\midrule
\multicolumn{13}{@{}l}{\textit{NAD}} \\
WSINDy (pooled)  & \textbf{1.000} & $6.1\times10^{-9}$ & $2.4\times10^{-7}$ & \textbf{0} & 0.800 & 0.179 & 0.056${\scriptstyle\pm0.090}$ & \textbf{0} & 0.722 & 0.374 & 0.103${\scriptstyle\pm0.124}$ & 3 \\
E-SINDy (pooled) & \textbf{1.000} & $\mathbf{6.0\times10^{-9}}$ & $\mathbf{2.3\times10^{-7}}$ & \textbf{0} & 0.111 & 10.105 & 0.194${\scriptstyle\pm0.097}$ & 2 & 0.074 & 499.294 & 0.558${\scriptstyle\pm0.022}$ & 7 \\
PDE-FIND              & 0.802 & 10.423 & 0.044${\scriptstyle\pm0.076}$ & 1 & 0.236 & 203.669 & 0.152${\scriptstyle\pm0.205}$ & 4 & 0.134 & 229.941 & 0.193${\scriptstyle\pm0.194}$ & 6 \\
MEDAL                 & \textbf{1.000} & $6.1\times10^{-9}$ & $2.4\times10^{-7}$ & \textbf{0} & \textbf{1.000} & \textbf{0.034} & \textbf{0.013}${\scriptstyle\pm0.015}$ & \textbf{0} & \textbf{1.000} & \textbf{0.117} & \textbf{0.029}${\scriptstyle\pm0.030}$ & \textbf{0} \\
\midrule
\multicolumn{13}{@{}l}{\textit{AC}} \\
WSINDy (pooled)  & \textbf{1.000} & $\mathbf{1.9\times10^{-7}}$ & $\mathbf{2.5\times10^{-8}}$ & \textbf{0} & 0.550 & 1.807 & 0.148${\scriptstyle\pm0.207}$ & \textbf{0} & \textbf{0.529} & \textbf{1.053} & \textbf{0.130}${\scriptstyle\pm0.124}$ & \textbf{0} \\
E-SINDy (pooled) & 0.882 & 0.296 & 0.025${\scriptstyle\pm0.072}$ & \textbf{0} & 0.476 & 92.985 & 0.149${\scriptstyle\pm0.162}$ & 3 & 0.395 & 199.773 & 0.184${\scriptstyle\pm0.149}$ & 6 \\
PDE-FIND              & 0.836 & 0.279 & 0.030${\scriptstyle\pm0.067}$ & \textbf{0} & 0.409 & 2266.200 & 0.143${\scriptstyle\pm0.115}$ & 4 & 0.182 & 1086.842 & 0.284${\scriptstyle\pm0.183}$ & 8 \\
MEDAL                 & \textbf{1.000} & $\mathbf{1.9\times10^{-7}}$ & $\mathbf{2.5\times10^{-8}}$ & \textbf{0} & \textbf{0.706} & \textbf{0.559} & \textbf{0.131}${\scriptstyle\pm0.205}$ & \textbf{0} & 0.618 & 0.985 & 0.073${\scriptstyle\pm0.037}$ & 3 \\
\midrule
\multicolumn{13}{@{}l}{\textit{DAB}} \\
WSINDy (pooled)  & \textbf{0.950} & \textbf{0.014} & \textbf{0.021}${\scriptstyle\pm0.031}$ & \textbf{0} & \textbf{0.804} & \textbf{0.313} & \textbf{0.116}${\scriptstyle\pm0.063}$ & \textbf{0} & 0.316 & 1.774 & 0.348${\scriptstyle\pm0.123}$ & \textbf{1} \\
E-SINDy (pooled) & \textbf{0.950} & 0.014 & 0.021${\scriptstyle\pm0.031}$ & \textbf{0} & 0.635 & 0.405 & 0.242${\scriptstyle\pm0.159}$ & \textbf{0} & 0.303 & 1.879 & 0.556${\scriptstyle\pm0.251}$ & 3 \\
PDE-FIND              & 0.592 & 1.730 & 0.183${\scriptstyle\pm0.218}$ & 2 & 0.208 & 143.961 & 0.497${\scriptstyle\pm0.173}$ & 10 & 0.170 & 103.514 & all failed & 12 \\
MEDAL                 & \textbf{0.950} & \textbf{0.014} & \textbf{0.021}${\scriptstyle\pm0.031}$ & \textbf{0} & 0.754 & 0.362 & 0.133${\scriptstyle\pm0.058}$ & \textbf{0} & \textbf{0.405} & \textbf{1.047} & \textbf{0.288}${\scriptstyle\pm0.120}$ & \textbf{1} \\
\midrule
\multicolumn{13}{@{}l}{\textit{WEB}} \\
WSINDy (pooled)  & \textbf{0.827} & \textbf{0.149} & \textbf{0.037}${\scriptstyle\pm0.036}$ & \textbf{0} & 0.705 & 1.508 & 0.103${\scriptstyle\pm0.079}$ & \textbf{0} & 0.489 & 14.279 & 0.339${\scriptstyle\pm0.167}$ & 2 \\
E-SINDy (pooled) & 0.728 & 0.199 & 0.066${\scriptstyle\pm0.129}$ & 1 & 0.479 & 24.666 & 0.234${\scriptstyle\pm0.190}$ & 2 & 0.267 & 3.558 & 0.615${\scriptstyle\pm0.171}$ & 10 \\
PDE-FIND              & 0.527 & 3.073 & 0.203${\scriptstyle\pm0.226}$ & 5 & 0.337 & 888.090 & 0.632${\scriptstyle\pm0.216}$ & 12 & 0.262 & 188.275 & all failed & 15 \\
MEDAL                 & 0.733 & 0.283 & 0.042${\scriptstyle\pm0.041}$ & \textbf{0} & \textbf{0.787} & \textbf{0.156} & \textbf{0.083}${\scriptstyle\pm0.096}$ & \textbf{0} & \textbf{0.627} & \textbf{0.474} & \textbf{0.303}${\scriptstyle\pm0.203}$ & \textbf{0} \\
\midrule
\multicolumn{13}{@{}l}{\textit{VAN}} \\
WSINDy (pooled)  & \textbf{1.000} & \textbf{0.009} & \textbf{0.007}${\scriptstyle\pm0.003}$ & \textbf{0} & \textbf{0.583} & \textbf{0.488} & \textbf{0.200}${\scriptstyle\pm0.158}$ & \textbf{1} & 0.281 & 2.250 & 0.326${\scriptstyle\pm0.175}$ & 5 \\
E-SINDy (pooled) & \textbf{1.000} & 0.009 & 0.007${\scriptstyle\pm0.003}$ & \textbf{0} & 0.402 & 1.704 & 0.392${\scriptstyle\pm0.197}$ & 3 & 0.167 & 2.549 & 0.311${\scriptstyle\pm0.085}$ & 8 \\
PDE-FIND              & 0.647 & 7.783 & 0.106${\scriptstyle\pm0.168}$ & 3 & 0.257 & 262.620 & 0.766${\scriptstyle\pm0.033}$ & 13 & 0.163 & 78.909 & all failed & 15 \\
MEDAL                 & \textbf{1.000} & \textbf{0.009} & \textbf{0.007}${\scriptstyle\pm0.003}$ & \textbf{0} & 0.548 & 0.552 & 0.209${\scriptstyle\pm0.150}$ & \textbf{1} & \textbf{0.257} & \textbf{1.351} & \textbf{0.350}${\scriptstyle\pm0.179}$ & \textbf{0} \\
\bottomrule
\end{tabular}
\end{table}

\begin{figure}[t]
\centering
\includegraphics[width=\textwidth]{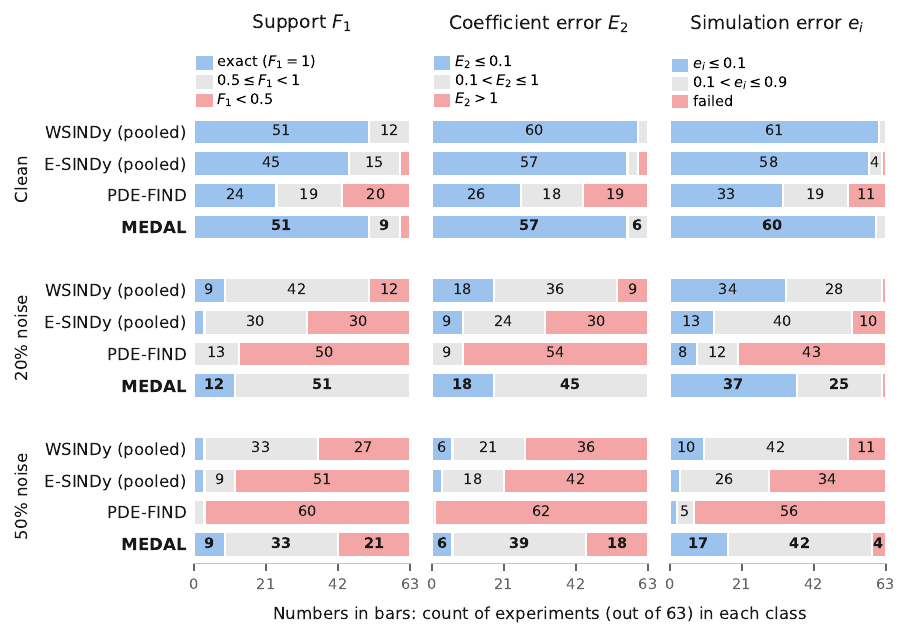}
\caption{Class breakdown of Table~\ref{tab:main_results} over the $63$ tasks. For each metric, every bar sorts the tasks of one setting into a good (blue), intermediate (grey) and poor (red) class; ``failed'' are the simulations counted by $F_n$.}
\label{fig:main_results_summary}
\end{figure}

\begin{table}[htb]
\centering
\scriptsize
\setlength{\tabcolsep}{5pt}
\caption{Cost of the runs in Table~\ref{tab:main_results}, averaged over the five collections: discovery time per equation $\overline{\text{TT}}$ (collection total divided by the number of equations) and peak resident set size $\overline{\text{PRSS}}$. Every method runs in its own process with single-threaded linear algebra (MEDAL's bootstrap included), so $\overline{\text{TT}}$ compares single-core work and $\overline{\text{PRSS}}$ is the method's own peak; both include building the method's design matrices, and $\overline{\text{PRSS}}$ includes a common $\sim$420\,MB interpreter-and-data baseline.}
\label{tab:main_cost}
\begin{tabular}{lcccccc}
\toprule
& \multicolumn{2}{c}{\textbf{Clean}} & \multicolumn{2}{c}{\textbf{20\% noise}} & \multicolumn{2}{c}{\textbf{50\% noise}} \\
\cmidrule(lr){2-3}\cmidrule(lr){4-5}\cmidrule(lr){6-7}
\textbf{Method} & $\overline{\text{TT}}$ (s) & $\overline{\text{PRSS}}$ (MB) & $\overline{\text{TT}}$ (s) & $\overline{\text{PRSS}}$ (MB) & $\overline{\text{TT}}$ (s) & $\overline{\text{PRSS}}$ (MB) \\
\midrule
WSINDy (pooled)       & 0.3 & 430 & 0.4 & 429 & 0.3 & 429 \\
E-SINDy (pooled)      & 3.7 & 442 & 4.6 & 441 & 3.5 & 442 \\
PDE-FIND              & 2.0 & 438 & 36.9 & 434 & 34.5 & 434 \\
MEDAL                 & 2.2 & 430 & 2.6 & 430 & 2.5 & 429 \\
\bottomrule
\end{tabular}
\end{table}

\subsection{Results of MEDAL}
\label{sec:results}
Table~\ref{tab:main_results} summarizes the discovery performance at the three noise levels. On clean data, pooled WSINDy and MEDAL both achieve $F_1 = 1.0$ on NAD, AC, and VAN, while pooled WSINDy, pooled Ensemble-SINDy, and MEDAL achieve $F_1 = 0.95$ on DAB, with $E_2$ on the order of $10^{-2}$ or lower and no failed forward simulations on DAB.

The differences between methods become more pronounced with noise. At $20\%$ noise, MEDAL achieves the highest mean $F_1$ score of $0.759$, compared with $0.689$ for pooled WSINDy, $0.421$ for pooled Ensemble-SINDy, and $0.289$ for PDE-FIND. Relative to pooled WSINDy, MEDAL improves the $F_1$ score by $0.20$, $0.16$, and $0.08$ on NAD, AC, and WEB, respectively, while pooled WSINDy performs slightly better on DAB ($0.05$) and VAN ($0.04$). At $50\%$ noise, the mean $F_1$ score of MEDAL is $0.581$, compared with $0.467$ for pooled WSINDy. MEDAL achieves higher $F_1$ scores on four of the five collections, with the largest improvement of $0.28$ on NAD. Although its $F_1$ score is slightly lower on VAN ($0.02$), MEDAL produces no failed forward simulations, compared with five for pooled WSINDy, and achieves a $40\%$ reduction in $E_2$.

Similar improvements are observed in coefficient recovery, $E_2$. At $50\%$ noise, MEDAL achieves the lowest $E_2$ across all five collections, with approximately threefold and thirtyfold reductions relative to pooled WSINDy on NAD and WEB, respectively. Across the $189$ test cases ($63$ experiments evaluated at three noise levels), MEDAL produces only $5$ failed forward simulations, compared with $12$ for pooled WSINDy, $45$ for pooled Ensemble-SINDy, and $110$ for PDE-FIND. Comparing the results in Table~\ref{tab:main_results} with the per-task results in Appendix~\ref{app:per_task} allows us to distinguish the benefits of pooling multiple realizations from those of collective equation discovery. For NAD at $20\%$ noise, the total improvement of $0.75$ in $F_1$ over per-task WSINDy consists of an improvement of $0.55$ from pooling and a further improvement of $0.20$ from applying MEDAL.

Table~\ref{tab:main_cost} summarizes the computational cost of the discovery methods. MEDAL requires $1.2$--$3.0$\,s of single-core computation per equation on clean data and $1.6$--$3.5$\,s on noisy data. Its computational time is $2$--$3$ times that of pooled WSINDy for the first-order time-derivative collections, where term selection is performed on a stride-$(3,3)$ subsample, and $9$--$16$ times that for the second-order time-derivative collections. Pooled Ensemble-SINDy requires $0.7$--$5.7$ times the computational time of MEDAL. PDE-FIND has a comparable computational cost on clean data but is $4$--$45$ times slower on noisy data, primarily due to the computational cost of polynomial differentiation.

Table~\ref{tab:main_cost} shows that pooled WSINDy is faster than MEDAL in every setting. The reason is the amount of work inside each fit. A pooled WSINDy fit is a single MSTLS solve on the stacked system, so one equation costs one such solve. MEDAL fits the whole collection at once, but it repeats the MSTLS solve on many bootstrap samples for every equation to estimate how stable each candidate term is. This resampling multiplies the number of solves by the number of bootstrap rounds.

Figure~\ref{fig:main_results_summary} classifies the results in Table~\ref{tab:main_results} into good, intermediate, and poor performance categories for each metric. On clean data, pooled WSINDy and MEDAL exhibit comparable performance, both recovering $51$ exact supports and achieving simulation errors of $e_i \leq 0.1$ on at least $60$ tasks. In the presence of noise, the advantage becomes particularly evident in reducing poorly recovered tasks. At $20\%$ noise, MEDAL is the only method with no tasks exhibiting $F_1 < 0.5$ or $E_2 > 1$, compared with $12$ and $9$ tasks for pooled WSINDy and $50$ and $54$ tasks for PDE-FIND, respectively. MEDAL also recovers the largest number of exact supports ($12$, compared with $9$, $3$, and $0$ for pooled WSINDy, pooled Ensemble-SINDy, and PDE-FIND, respectively). At $50\%$ noise, MEDAL achieves the most exact support recoveries ($9$), the most simulations with $e_i \leq 0.1$ ($17$), and the fewest failed forward simulations ($4$). Furthermore, the number of tasks with $E_2 > 1$ is reduced by half relative to pooled WSINDy ($18$ compared with $36$). Detailed per-task distributions, medians, and equations for which MEDAL exhibits limited recovery performance are provided in Appendix~\ref{app:per_task} (Figure~\ref{fig:main_results_per_experiment}).

Beyond these evaluation metrics, MEDAL exactly recovers the SST set in twelve of the fifteen runs. Specifically, the shared terms $\{u_{xx}, uu_x\}$ are recovered on NAD at all three noise levels, $\{u, u^3, u_{xx}\}$ on clean AC, and $\{u_{xx}\}$ on DAB up to $20\%$ noise. MEDAL also correctly identifies the empty SST sets of WEB and VAN at all three noise levels, demonstrating its ability to avoid imposing shared structures when no globally shared terms exist.
The three exceptions involve either incomplete recovery of the SST set or incorrect identification of individual terms as shared. For AC, MEDAL identifies only $u$ as SST at $20\%$ noise and $\{u, u_{xx}\}$ at $50\%$ noise, with the remaining shared terms identified as IST in individual groups. For DAB at $50\%$ noise, the cubic term $u^3$ is incorrectly identified as SST alongside the true shared term $u_{xx}$.

The corresponding stability selection paths of MEDAL are presented in Appendix~\ref{app:stability_paths} for clean data (Figure~\ref{fig:stability_clean}) and data with $20\%$ noise (Figure~\ref{fig:stability_noisy}). On clean data, all collections exhibit a clear separation between genuine and spurious terms, with the selection frequencies of genuine terms remaining at $\hat{\Pi} = 1$ and those of spurious terms remaining at $\hat{\Pi} = 0$ over nearly the entire range of threshold values. Consequently, the SST/IST decomposition is stable over a broad range of $\lambda$ rather than depending on a particular threshold value. At $20\%$ noise, the selection frequencies of spurious terms increase for smaller values of $\lambda$, reducing the separation between genuine and spurious terms. Nevertheless, for NAD, the SSTs $u_{xx}$ and $uu_x$ and the ISTs $u_{xxxx}$ (KS) and $u_{xxx}$ (KdV-Burgers) maintain selection frequencies above $\pi_{\text{thr}}$ throughout the region satisfying the expected false positive (EFP) bound. For the more challenging collections, the selection frequencies of several genuine shared terms fall below $\pi_{\text{thr}}$ near the boundary of this region, explaining the incorrect recovery of the SST sets discussed above.

\subsection{Evaluation of the IOC Test}
\label{sec:results_inout}

Once a PDE collection has been discovered, its SST and IST masks provide a structural representation that can be used to assess the compatibility of previously unseen governing equations with the collection. We evaluate the IOC test on eleven unseen PDEs across the five discovered collections, and report the results in Table~\ref{tab:inout_all}. For each candidate equation, we generate three noise-free trajectories under different initial conditions.

\begin{figure}[t]
\centering
\includegraphics{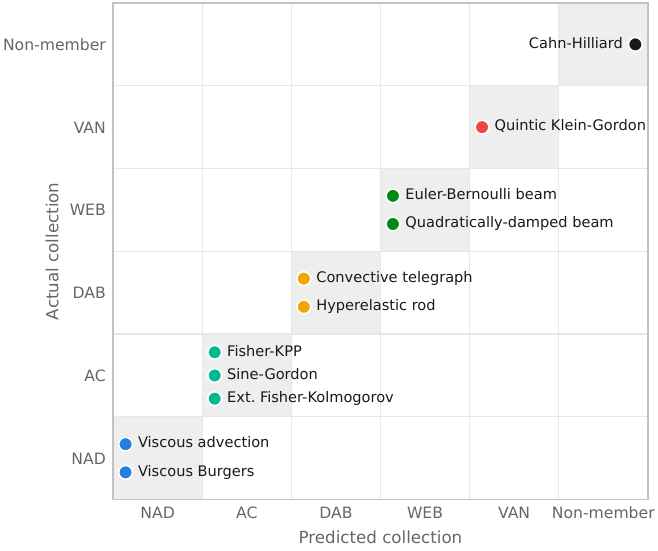}%
\caption{IOC classification of the eleven unseen PDEs in Table~\ref{tab:inout_all} using clean data. Grey diagonal cells indicate correct classifications.}
\label{fig:ioc_test}
\end{figure}

Figure~\ref{fig:ioc_test} summarizes the verdicts. We plot each examined equation at the collection predicted by the IOC test (horizontal axis) and at the collection it actually belongs to (vertical axis), so a correct verdict lies on the diagonal. All eleven candidates lie on it: two first-order candidates are assigned to NAD, and three to AC, Cahn-Hilliard is declared a non-member, and the five second-order candidates are assigned to DAB (two), WEB (two) and VAN (one). Five candidates are contained in masks of more than one collection, and for each of them the cross-collection rule selects one of the qualifying collections.

The IOC test correctly classifies all six first-order candidates and accurately recovers the physical coefficients in four cases. Two examples illustrate the importance of evaluating candidates across multiple collections. Fisher-KPP is correctly rejected by the NAD collection ($r = 0.68$), whereas its governing support is contained in the Burgers-Huxley mask of the AC collection, allowing accurate recovery of its coefficients. Viscous Burgers is represented equally well by the Convection mask of NAD and the Burgers-Huxley mask of AC, both yielding $r \approx 4\times10^{-8}$. The two-term Convection mask is selected over the five-term Burgers-Huxley mask in accordance with the principle of parsimony.

Cahn-Hilliard provides an example of an out-of-collection equation. Although it shares the diffusion term $u_{xx}$ with the AC collection, its nonlinear flux term $(u^3)_{xx}$ cannot be represented by any learned mask. Consequently, none of the collections achieves a residual below the classification threshold $\tau_{\text{cls}}$. Even the union mask of AC yields a residual of $r_{\cup} = 0.597$, confirming its rejection under the prescribed classification criterion.

The Sine-Gordon equation illustrates approximate structural compatibility. Although its reaction term $\sin(u)-0.5u$ is not explicitly represented in the candidate library, it can be approximated by a cubic polynomial over the tested amplitude range ($|u| \leq 3$). Consequently, the IOC test classifies the equation as in-collection for AC with $r = 0.040$ and recovers the approximate governing equation $u_t = 0.4200\,u - 0.1115\,u^3 + 0.1001\,u_{xx}$. The recovered coefficients correspond to a regression-based polynomial approximation over the observed data range rather than the Taylor approximation $0.5u-u^3/6$.

All five second-order candidates are correctly classified as in-collection, with accurate recovery of their physical coefficients. The convective telegraph and hyperelastic rod equations are assigned to DAB($\Phi^4$) with residuals of $2\times10^{-4}$ and $1\times10^{-5}$, respectively. The quintic Klein-Gordon equation is assigned to VAN(QKV5) with $r = 0.026$, and the Euler-Bernoulli beam equation to WEB(QFB5) with $r = 0.001$. For the latter, the VAN(CFB) mask, which also contains three terms, yields a residual only $3\times10^{-9}$ higher.

The quadratically damped beam illustrates the collection union mask $G_{\cup}$. Its governing terms $u_{xxxx}$, $u_t$, and $u^2u_t$ are distributed across multiple members of WEB, such that no individual member mask contains all three terms. The lowest residual among the individual member masks is $0.646$, and none of the member masks across the second-order collections satisfies the classification criterion. However, the WEB union mask reduces the residual to $0.011$ and recovers the dominant governing terms as $u_{tt} = -0.560\,u^2u_t - 0.375\,u_t - 0.030\,u_{xxxx}$, closely matching the reference equation $u_{tt} = -0.561\,u^2u_t - 0.375\,u_t - 0.030\,u_{xxxx}$. The remaining seven terms have substantially smaller coefficients, including $-0.003\,u$, $3.4\times10^{-5}\,u^2u_{xx}$, and five coefficients with magnitudes below $2\times10^{-5}$. The VAN union mask also contains all three governing terms and achieves a comparable residual ($r = 0.011$). WEB is selected because its union mask contains one fewer term, in accordance with the principle of parsimony.

The hyperelastic rod and quintic Klein-Gordon equations further demonstrate the importance of prioritizing individual member masks over collection union masks. For both equations, the WEB union mask achieves lower residuals than the selected member masks ($2\times10^{-8}$ versus $1\times10^{-5}$ and $0.023$ versus $0.026$, respectively). However, the resulting ten-term models contain nine and seven coefficients, respectively, with magnitudes below $0.015$. Selection based solely on the residual would therefore favor unnecessarily complex governing structures. Prioritizing admissible member masks preserves more parsimonious representations while retaining the union mask for candidates that cannot be adequately represented by any individual member.

\begin{table}[t]
\centering
\scriptsize
\renewcommand{\arraystretch}{1.15}
\setlength{\tabcolsep}{4pt}
\caption{Results of the in-collection, out-of-collection (IOC) test on clean data.
$r_{\min}$ is the best member residual (threshold $\tau_{\text{cls}} = 0.05$).
$r_{\cup}$ is the residual of the union mask $G_{\cup}$, whose columns are $\mathcal{S}_{\text{SST}} \cup \bigcup_g \mathcal{S}^{(g)}_{\text{IST}}$ within a single collection.
The line below each candidate ($\hookrightarrow$) is the equation discovered on the winning mask; $(+n)$: further terms of that mask, all with $|c| < 0.015$.}
\label{tab:inout_all}
\begin{tabular*}{\linewidth}{@{\extracolsep{\fill}}lccccl@{}}
\toprule
\textbf{Equation} & \multicolumn{3}{c}{\textbf{best member residual} $r_{\min}$} & \makecell{\textbf{SST $\cup$ ISTs}\\ $r_{\cup}$} & \textbf{residual test} \\
\midrule
 & NAD & AC & & & \\
\cmidrule(lr){2-3}
\makecell[l]{Viscous Advection\\ $u_t = -uu_x + 0.1u_{xx}$}
 & $\mathbf{6\times10^{-8}}$ & $6\times10^{-8}$ & & \makecell{$6\times10^{-8}$\\ (NAD)} & \makecell[l]{NAD /\\ Convection} \\
\multicolumn{6}{@{}l}{\quad$\hookrightarrow$\ $u_t = -1.000\,uu_{x} + 0.100\,u_{xx}$} \\
\midrule
\makecell[l]{Fisher-KPP\\ $u_t = uu_x + 0.1u_{xx} + u(1-u)$}
 & 0.677 & $\mathbf{4\times10^{-7}}$ & & \makecell{$4\times10^{-7}$\\ (AC)} & \makecell[l]{AC /\\ Burgers-Huxley} \\
\multicolumn{6}{@{}l}{\quad$\hookrightarrow$\ $u_t = +1.000\,uu_{x} + 1.000\,u - 1.000\,u^2 + 0.100\,u_{xx} - 1.4{\times}10^{-6}\,u^3$} \\
\midrule
\makecell[l]{Sine-Gordon\\ $u_t = 0.1u_{xx} + \sin(u) - 0.5u$}
 & 0.447 & \textbf{0.040} & & \makecell{0.040\\ (AC)} & \makecell[l]{AC /\\ Allen-Cahn} \\
\multicolumn{6}{@{}l}{\quad$\hookrightarrow$\ $u_t = +0.420\,u - 0.112\,u^3 + 0.1001\,u_{xx}$} \\
\midrule
\makecell[l]{Viscous Burgers\\ $u_t = uu_x + 0.1u_{xx}$}
 & $\mathbf{4\times10^{-8}}$ & $4\times10^{-8}$ & & \makecell{$4\times10^{-8}$\\ (NAD)} & \makecell[l]{NAD /\\ Convection} \\
\multicolumn{6}{@{}l}{\quad$\hookrightarrow$\ $u_t = +1.000\,uu_{x} + 0.100\,u_{xx}$} \\
\midrule
\makecell[l]{Ext.\ Fisher-Kolmogorov\\ $u_t = -0.01u_{xxxx} + u_{xx} + u - u^3$}
 & 0.718 & $\mathbf{1\times10^{-7}}$ & & \makecell{$1\times10^{-7}$\\ (AC)} & \makecell[l]{AC /\\ Swift-Hohenberg} \\
\multicolumn{6}{@{}l}{\quad$\hookrightarrow$\ $u_t = +1.000\,u_{xx} - 1.000\,u^3 + 1.000\,u - 0.010\,u_{xxxx}$} \\
\midrule
\makecell[l]{Cahn-Hilliard\\ $u_t = -u_{xxxx} + (3u^2-1)u_{xx} + 6u u_x^2$}
 & 0.662 & 0.658 & & \makecell{0.597\\ (AC)} & out \\
\multicolumn{6}{@{}l}{\quad$\hookrightarrow$\ -} \\
\midrule
 & DAB & WEB & VAN & & \\
\cmidrule(lr){2-4}
\makecell[l]{Convective telegraph \\ $u_{tt} = 0.480\,u_{xx} - 0.250\,u_t - 0.521\,u - 0.259\,uu_x$}
 & $\mathbf{2\times10^{-4}}$ & 0.368 & 0.366 & \makecell{$2\times10^{-4}$\\ (DAB)} & \makecell[l]{DAB /\\ $\Phi^4$} \\
\multicolumn{6}{@{}l}{\quad$\hookrightarrow$\ $u_{tt} = -0.524\,u + 0.480\,u_{xx} - 0.259\,uu_{x} - 0.250\,u_t - 1.2{\times}10^{-5}\,u^3$} \\
\midrule
\makecell[l]{Hyperelastic rod \\ $u_{tt} = 1.133\,u_{xx}$}
 & $\mathbf{1\times10^{-5}}$ & 0.004 & 0.004 & \makecell{$2\times10^{-8}$\\ (WEB)} & \makecell[l]{DAB /\\ $\Phi^4$} \\
\multicolumn{6}{@{}l}{\quad$\hookrightarrow$\ $u_{tt} = +1.132\,u_{xx} - 0.003\,u - 2.9{\times}10^{-6}\,uu_x + 1.2{\times}10^{-6}\,u^3 + 9.2{\times}10^{-8}\,u_t$} \\
\midrule
\makecell[l]{Quintic Klein-Gordon \\ $u_{tt} = 0.480\,u_{xx} - 0.157\,u_t - 1.762\,u^5$}
 & 0.093 & 0.237 & \textbf{0.026} & \makecell{0.023\\ (WEB)} & \makecell[l]{VAN /\\ QKV5} \\
\multicolumn{6}{@{}l}{\quad$\hookrightarrow$\ $u_{tt} = -1.777\,u^5 + 0.480\,u_{xx} - 0.156\,u_t + 0.001\,u_{xxt}$} \\
\midrule
\makecell[l]{Euler-Bernoulli beam \\ $u_{tt} = -0.048\,u_{xxxx}$}
 & 0.535 & $\mathbf{0.001}$ & 0.001 & \makecell{0.001\\ (VAN)} & \makecell[l]{WEB /\\ QFB5} \\
\multicolumn{6}{@{}l}{\quad$\hookrightarrow$\ $u_{tt} = -0.048\,u_{xxxx} - 0.003\,u + 3.7{\times}10^{-6}\,u^5$} \\
\midrule
\makecell[l]{Quadratically-damped beam \\ $u_{tt} = -0.030\,u_{xxxx} - 0.375\,u_t - 0.561\,u^2u_t$}
 & 0.736 & 0.653 & 0.646 & \makecell{$\mathbf{0.011}$\\ (WEB)} & \makecell[l]{WEB /\\ SST $\cup$ ISTs} \\
\multicolumn{6}{@{}l}{\quad$\hookrightarrow$\ $u_{tt} = -0.560\,u^2u_t - 0.375\,u_t - 0.030\,u_{xxxx} - 0.003\,u + 3.4{\times}10^{-5}\,u^2u_{xx}$ $(+5)$} \\
\bottomrule
\end{tabular*}
\end{table}

\section{Conclusion}

We introduced MEDAL, a hierarchical sparse-regression framework for the collective discovery of governing PDEs. MEDAL combines weak-form feature construction with hierarchical support selection to identify shared structure terms (SST) common to all equations in a collection and individual structure terms (IST) common to all tasks within an equation but not shared across the entire collection. The framework uses bootstrap stability selection with a shrinkage-free MSTLS inner solver to gather evidence for governing terms at both the collection and equation levels. The identified governing structures are then refined through EBIC-based model selection, and their coefficients are estimated with pooled least-squares refitting without regularization-induced shrinkage.

We evaluated MEDAL on five PDE collections comprising $21$ randomly selected equations. MEDAL exactly recovers the SST sets in twelve of the fifteen runs, including the empty SST sets of WEB and VAN at all three noise levels. On clean data, MEDAL and the pooled weak-form baselines perform comparably, with mean support recovery $F_1$ scores ranging from $0.91$ to $0.96$. Under noisy conditions, MEDAL achieves the highest mean $F_1$ score at both $20\%$ and $50\%$ noise, the lowest coefficient error across all five collections at $50\%$ noise, and fewer than half as many failed forward simulations as the closest baseline, while requiring approximately one to four seconds of single-core computation per equation.

Furthermore, the learned structural masks enable an in-collection/out-of-collection (IOC) test to assess the compatibility of unseen PDEs with previously discovered collections. The test correctly classifies all eleven unseen candidates using clean data and accurately estimates the governing coefficients in nine cases. The quadratically damped beam shows the added value of the collection union mask, which enables identification of equations whose governing terms are distributed across multiple members of a collection.

Despite these improvements in IOC test, recovering governing terms with weak contributions to the observed dynamics remains challenging under high noise levels. This is particularly evident in the Allen-Cahn collection, where the shared diffusion coefficient is two orders of magnitude smaller than the reaction coefficients. The IOC test also has limitations. In particular, its classification criterion relies on a relative residual threshold that is not calibrated to the noise level of the unseen observations. Consequently, the IOC test is evaluated only on clean data in this study.

The present study is restricted to one-dimensional PDEs with periodic boundary conditions and candidate libraries containing the true governing terms. Future work will investigate extensions to higher-dimensional systems, more general boundary conditions, and incomplete candidate libraries. Another important direction is developing a noise-calibrated IOC test, potentially through bootstrap estimation of the residual distribution associated with the learned structural masks.

\bibliography{references}

\begin{thebibliography}{10}

\bibitem{brunton:2016:PNAS}
Steven~L Brunton, Joshua~L Proctor, and J~Nathan Kutz.
\newblock Discovering governing equations from data by sparse identification of
  nonlinear dynamical systems.
\newblock {\em Proceedings of the National Academy of Sciences},
  113(15):3932--3937, 2016.

\bibitem{rudy:2017:SciAdv}
Samuel~H Rudy, Steven~L Brunton, Joshua~L Proctor, and J~Nathan Kutz.
\newblock Data-driven discovery of partial differential equations.
\newblock {\em Science Advances}, 3(4):e1602614, 2017.

\bibitem{whitham:1974:waves}
Gerald~B. Whitham.
\newblock {\em Linear and Nonlinear Waves}.
\newblock Wiley, New York, 1974.

\bibitem{cross:1993:RMP}
Mark~C. Cross and Pierre~C. Hohenberg.
\newblock Pattern formation outside of equilibrium.
\newblock {\em Reviews of Modern Physics}, 65(3):851--1112, 1993.

\bibitem{maddu:2022:PRSA}
Suryanarayana Maddu, Bevan~L. Cheeseman, Ivo~F. Sbalzarini, and Christian~L.
  M{\"u}ller.
\newblock Stability selection enables robust learning of differential equations
  from limited noisy data.
\newblock {\em Proceedings of the Royal Society A: Mathematical, Physical and
  Engineering Sciences}, 478(2262):20210916, 2022.

\bibitem{lounici:2011:AoS}
Karim Lounici, Massimiliano Pontil, Alexandre~B. Tsybakov, and Sara van~de
  Geer.
\newblock Oracle inequalities and optimal inference under group sparsity.
\newblock {\em The Annals of Statistics}, 39(4):2164--2204, 2011.

\bibitem{obozinski:2010:SC}
Guillaume Obozinski, Ben Taskar, and Michael~I. Jordan.
\newblock Joint covariate selection and joint subspace selection for multiple
  classification problems.
\newblock {\em Statistics and Computing}, 20(2):231--252, 2010.

\bibitem{negahban:2011:IEEE}
Sahand~N. Negahban and Martin~J. Wainwright.
\newblock Simultaneous support recovery in high dimensions: Benefits and perils
  of block $\ell_1/\ell_\infty$-regularization.
\newblock {\em IEEE Transactions on Information Theory}, 57(6):3841--3863,
  2011.

\bibitem{Jalali:2010:NIPS}
Ali Jalali, Sujay Sanghavi, Chao Ruan, and Pradeep Ravikumar.
\newblock A dirty model for multi-task learning.
\newblock In J.~Lafferty, C.~Williams, J.~Shawe-Taylor, R.~Zemel, and
  A.~Culotta, editors, {\em Advances in Neural Information Processing Systems},
  volume~23, pages 964--972, 2010.

\bibitem{rudy:2019:SIADS}
Samuel Rudy, Alessandro Alla, Steven~L. Brunton, and J.~Nathan Kutz.
\newblock Data-driven identification of parametric partial differential
  equations.
\newblock {\em SIAM Journal on Applied Dynamical Systems}, 18(2):643--660,
  2019.

\bibitem{schaeffer:2017:arxiv}
Hayden Schaeffer, Giang Tran, and Rachel Ward.
\newblock Learning dynamical systems and bifurcation via group sparsity.
\newblock arXiv preprint arXiv:1709.01558, 2017.

\bibitem{Tod:2021:NeurlPS}
Georges Tod, Gert-Jan Both, and Remy Kusters.
\newblock Discovering {PDEs} from multiple experiments.
\newblock In {\em Proceedings of the NeurIPS 2021 Workshop on Machine Learning
  and the Physical Sciences (ML4PS)}, 2021.

\bibitem{xu:2026:MCOPDE}
Hao Xu, Siyu Lou, Yuntian Chen, and Dongxiao Zhang.
\newblock Joint discovery of governing partial differential equations from
  multi-source datasets by competitive optimization.
\newblock arXiv preprint arXiv:2606.30699, 2026.

\bibitem{Messenger:2021:JCP}
Daniel~A Messenger and David~M Bortz.
\newblock Weak {SINDy} for partial differential equations.
\newblock {\em Journal of Computational Physics}, 443:110525, 2021.

\bibitem{Fasel:2022:PRS}
Urban Fasel, J~Nathan Kutz, Bingni~W Brunton, and Steven~L Brunton.
\newblock Ensemble-{SINDy}: Robust sparse model discovery in the low-data,
  high-noise limit, with active learning and control.
\newblock {\em Proceedings of the Royal Society A: Mathematical, Physical and
  Engineering Sciences}, 478(2260):20210904, 2022.

\bibitem{tang:2023:JCP}
Mengyi Tang, Wenjing Liao, Rachel Kuske, and Sung~Ha Kang.
\newblock {WeakIdent}: Weak formulation for identifying differential equations
  using narrow-fit and trimming.
\newblock {\em Journal of Computational Physics}, 483:112069, 2023.

\bibitem{both:2021:JCP}
Gert-Jan Both, Subham Choudhury, Pierre Sens, and Remy Kusters.
\newblock {DeepMoD}: Deep learning for model discovery in noisy data.
\newblock {\em Journal of Computational Physics}, 428:109985, 2021.

\bibitem{xu:2021:PRR}
Hao Xu and Dongxiao Zhang.
\newblock Robust discovery of partial differential equations in complex
  situations.
\newblock {\em Physical Review Research}, 3(3):033270, 2021.

\bibitem{chen:2021:NatCommun}
Zhao Chen, Yang Liu, and Hao Sun.
\newblock Physics-informed learning of governing equations from scarce data.
\newblock {\em Nature Communications}, 12(1):6136, 2021.

\bibitem{nicolaou:2023:PRR}
Zachary~G Nicolaou, Guanyu Huo, Yihui Chen, Steven~L Brunton, and J~Nathan
  Kutz.
\newblock Data-driven discovery and extrapolation of parameterized
  pattern-forming dynamics.
\newblock {\em Physical Review Research}, 5(4):L042017, 2023.

\bibitem{mouli:2024:ICLR}
S.~Chandra Mouli, Muhammad~Ashraful Alam, and Bruno Ribeiro.
\newblock {MetaPhysiCa}: Improving {OOD} robustness in physics-informed machine
  learning.
\newblock In {\em International Conference on Learning Representations (ICLR)},
  2024.

\bibitem{mangan:2019:PRSA}
Niall~M Mangan, Travis Askham, Steven~L Brunton, J~Nathan Kutz, and Joshua~L
  Proctor.
\newblock Model selection for hybrid dynamical systems via sparse regression.
\newblock {\em Proceedings of the Royal Society A: Mathematical, Physical and
  Engineering Sciences}, 475(2223):20180534, 2019.

\bibitem{meinshausen:2010:JRS}
Nicolai Meinshausen and Peter B{\"u}hlmann.
\newblock Stability selection.
\newblock {\em Journal of the Royal Statistical Society Series B: Statistical
  Methodology}, 72(4):417--473, 2010.

\bibitem{chen2008extended}
Jiahua Chen and Zehua Chen.
\newblock Extended {B}ayesian information criteria for model selection with
  large model spaces.
\newblock {\em Biometrika}, 95(3):759--771, 2008.

\bibitem{stephany:2022:NN}
Robert Stephany and Christopher Earls.
\newblock {PDE-READ}: Human-readable partial differential equation discovery
  using deep learning.
\newblock {\em Neural Networks}, 154:360--382, 2022.

\bibitem{Sitzmann:2020:NeurlPS}
Vincent Sitzmann, Julien Martel, Alexander Bergman, David Lindell, and Gordon
  Wetzstein.
\newblock Implicit neural representations with periodic activation functions.
\newblock {\em Advances in Neural Information Processing Systems},
  33:7462--7473, 2020.

\end{thebibliography}
\bibliographystyle{unsrt}

\clearpage
\appendix
{\LARGE\bfseries Appendix}

\addcontentsline{toc}{section}{Appendix}

\section{Stability Selection}
\label{app:stability_selection}

This section describes the stability selection procedure introduced in Section~\ref{sec:sparsity}. The inputs are the weak-form regression systems $\{(\boldsymbol{\Theta}^{(k)}, \mathbf{b}^{(k)})\}_{k=1}^{K}$, one for each task (experiment), and the partition of the $K$ tasks into $G$ groups (equations).

For the first-order time derivative collections (NAD and AC), the weak query points are subsampled with stride $(3,3)$ in $(x,t)$ before stability selection to reduce the computational cost of the repeated regression solves. The subsequent coefficient refitting stage described in Section~\ref{sec:sparsity} uses the full weak-form systems, which are also used by the pooled weak-form baselines. For the second-order time derivative collections, both stages use the weak query grid constructed with stride $(2,2)$, as described in Appendix~\ref{app:second_order_setting}.

We generate $B = 50$ replicates by sampling half of the $N$ weak query rows without replacement. For each replicate $b$, the same row index set $\mathcal{R}_b$ is applied to every task, ensuring consistent query-point subsampling across experiments. The random seeds for the $B$ replicates are generated from a fixed run seed of $42$ to ensure reproducibility.

For each replicate $b$ and group $g$, we stack the subsampled weak-form systems of all tasks belonging to the group, denoted by $\boldsymbol{\Theta}^{(g)}_b = [\boldsymbol{\Theta}^{(k)}_{\mathcal{R}_b}]_{k \in g}$ and $\mathbf{b}^{(g)}_b = [\mathbf{b}^{(k)}_{\mathcal{R}_b}]_{k \in g}$. We then apply MSTLS~\cite{Messenger:2021:JCP} over a logarithmically spaced grid of $n_\lambda = 30$ threshold values, $\Lambda = 10^{\,\text{linspace}(-4,\,0,\,30)}$. For a given $\lambda$, MSTLS starts from the unrestricted least-squares solution and retains coefficients satisfying the dominant-balance bounds
\begin{equation}
    \lambda \max\Bigl(1, \tfrac{\|\mathbf{b}^{(g)}_b\|_2}{\|[\boldsymbol{\Theta}^{(g)}_b]_{:,j}\|_2}\Bigr)
    \;\le\; |\xi_j| \;\le\;
    \tfrac{1}{\lambda} \min\Bigl(1, \tfrac{\|\mathbf{b}^{(g)}_b\|_2}{\|[\boldsymbol{\Theta}^{(g)}_b]_{:,j}\|_2}\Bigr).
\end{equation}
Least squares is repeatedly refitted on the retained support until the support no longer changes, requiring at most $P$ iterations~\cite{Messenger:2021:JCP}. These bounds account for both coefficient magnitudes and the relative magnitudes of the corresponding library columns and the regression target. Accordingly, the weak-form systems are passed to the solver without column normalization. Since each iteration employs ordinary least squares on the retained support, MSTLS avoids regularization-induced coefficient shrinkage.

Rather than prescribing a fixed threshold, we automatically select $\lambda \in \Lambda$ for each replicate $b$ and group $g$ by minimizing the MSTLS loss
\begin{equation}
    \label{eq:mstls_loss}
    L(\lambda) = \frac{\bigl\|\boldsymbol{\Theta}^{(g)}_b\,(\boldsymbol{\xi}_\lambda - \boldsymbol{\xi}_{\text{LS}})\bigr\|_2}
                      {\bigl\|\boldsymbol{\Theta}^{(g)}_b\,\boldsymbol{\xi}_{\text{LS}}\bigr\|_2}
                 + \frac{|\text{supp}(\boldsymbol{\xi}_\lambda)|}{P},
\end{equation}
which balances the deviation from the unrestricted least-squares fit against the number of retained library terms. The support corresponding to the selected threshold defines $S^{(g)}_b$ for that replicate. The median selected threshold across all replicates and groups is reported for each run in Appendix~\ref{app:stability_paths}.

The stability of each candidate term within a group is quantified by its empirical inclusion probability $\hat{\Pi}^{(g)}_j$, defined in equation~(\ref{eq:pi}). The SST and IST sets are identified from these inclusion probabilities using the hierarchical selection criterion in equation~(\ref{eq:mask}), with $\pi_{\text{thr}} = 0.9$ and $\pi_{\text{spec}} = 0.5$, followed by the cross-group evidence criterion described in Section~\ref{sec:sparsity}. The resulting support of group $g$ is given by $M^{(g)} = \mathcal{S}_{\text{SST}} \cup \mathcal{S}^{(g)}_{\text{IST}}$ and is shared by all tasks within that group. The governing coefficients are then estimated via pooled least-squares refitting, with EBIC-based backward elimination to refine the selected supports.

Under the assumptions of stability selection~\cite{meinshausen:2010:JRS}, the expected number of falsely selected terms (EFP) is bounded by:
\begin{equation}
    \mathbb{E}[V] \leq
    \frac{\hat{q}(\lambda)^2}{(2\pi_{\text{thr}} - 1)P},
\end{equation}
where $\hat{q}(\lambda)$ denotes the average number of terms selected across subsamples at threshold $\lambda$. In the penalty-based variant, this bound is used to select the regularization parameter $\alpha$, choosing the smallest value for which the estimated bound does not exceed the prescribed EFP level of $3$.

In contrast, MEDAL selects the MSTLS threshold independently for each replicate and group through equation~(\ref{eq:mstls_loss}). The EFP bound is therefore used as a diagnostic rather than as a threshold-selection criterion. Appendix~\ref{app:stability_paths} presents $\hat{q}(\lambda)$ and the corresponding EFP bound over $\Lambda$ to assess the selected thresholds relative to the prescribed EFP level.

\begin{table}[h]
\centering
\caption{Hyperparameters and computational settings of MEDAL. The same parameter values are used across all five PDE collections and all three noise levels.}
\label{tab:ss_hparams}
\begin{tabular}{@{}llc@{}}
\toprule
Symbol & Meaning & Value \\
\midrule
$B$ & Number of subsampling replicates & $50$ \\
- & Subsampling ratio & $1/2$ \\
$\Lambda$ & MSTLS threshold grid & $30$ points, $10^{-4}$ to $10^{0}$ \\
- & Maximum MSTLS iterations & $P$ \\
$\pi_{\text{thr}}$ & SST inclusion threshold (all equations per collection) & $0.9$ \\
$\pi_{\text{spec}}$ & IST inclusion threshold (all tasks per equation) & $0.5$ \\
- & Cross-group mean inclusion probability & $\geq 0.5$ \\
- & Within-group relative ridge coefficient norm & $>5\%$ \\
- & Ridge regularization for the evidence criterion & $10^{-6}$ \\
EFP & Expected false positive diagnostic level & $3$ \\
- & Selection stride $(x,t)$ (first/second order time derivative) & $(3,3)$ / $(2,2)$ \\
- & Random seed & $42$ \\
\bottomrule
\end{tabular}
\end{table}

\section{Experiment Settings of Each Collection}

\paragraph{NAD Collection}
\label{app:nad_setting}
We consider a collection of nonlinear advection-diffusion (NAD) PDEs on periodic domains with $t \in [0, 1]$, consisting of three members:
\begin{align}
    \text{Convection:}       &\quad u_t = u\,u_x + \alpha\,u_{xx}          & \alpha &= 0.1  \notag \\
    \text{Kuramoto-Sivashinsky (KS):} &\quad u_t = -u\,u_x - u_{xx} - u_{xxxx}  \notag\\
    \text{KdV-Burgers:}     &\quad u_t = u\,u_x + \nu\,u_{xx} + \beta\,u_{xxx} & \nu &= 0.1, \beta = 2 \notag
\end{align}

Convection is solved on $x \in [0, 2\pi)$, while KS and KdV-Burgers use the wider domain $x \in [0, 22)$. Reference solutions are generated using a pseudo-spectral solver with the $\tfrac{2}{3}$ de-aliasing rule for nonlinear terms and an explicit RK45 time integrator, with tolerances $r_{\text{tol}}=10^{-9}$ and $a_{\text{tol}}=10^{-11}$ and a maximum time step of $\Delta t_{\max}=10^{-3}$. Each equation is discretized on a uniform grid of $N_x=100$ spatial points and $N_t=100$ temporal snapshots. We consider three distinct initial conditions (ICs) for each equation, including a single Gaussian pulse, a superposition of two Gaussian pulses, and a multi-mode cosine function, yielding nine datasets in total.

All $9$ datasets are treated jointly.
The library is the $36$-term derivative-of-monomial grammar $\{\partial_x^q(u^m): q \le 4,\ m \le 7\}$.
Every column of the library is a convolution of the raw field with derivatives of the test function $\varphi(x,t) = \psi(x)\,\psi(t)$, $\psi(s) = (1 - s^2)^p$, as in Section~\ref{sec:methodology}.
$\tau_{\psi} = 10^{-10}$ at the support boundary, never less than one more than the highest derivative order in the library. Query points cover the whole space-time grid at unit stride for the reported systems and stride $(3,3)$
inside the bootstrap loop (Appendix~\ref{app:stability_selection}).

\paragraph{Allen-Cahn Collection}
\label{app:ac_setting}

The Allen-Cahn (AC) collection comprises four PDEs containing reaction terms associated with the Allen-Cahn bistable nonlinearity. All equations are solved on periodic spatial domains over $t \in [0,1]$:
\begin{align}
    \text{Allen-Cahn (AC):} \quad
        & u_t = \varepsilon^2\, u_{xx} + \alpha\, u - \beta\, u^3, & \varepsilon &= 0.1,\; \alpha = 1,\; \beta = 1 \notag \\
    \text{AC-Advection (ACA):} \quad
        & u_t = \varepsilon^2\, u_{xx} + \alpha\, u - \beta\, u^3 - c\, u_x, & \varepsilon &= 0.5,\; \alpha = 1,\; \beta = 1,\; c = 1 \notag  \\
    \text{Burgers-Huxley (BH):} \quad
        & u_t = u_{xx} - \alpha\, u\, u_x + \beta\, u(1-u)(u-\gamma), & \alpha &= 1,\; \beta = 1,\; \gamma = {-0.5} \notag  \\
    \text{Swift-Hohenberg (SH):} \quad
        & u_t = -2\, u_{xx} + (r-1)\, u - u^3 - u_{xxxx}, & r &= 0.3 \notag
\end{align}

The AC, ACA, and BH equations are solved on $x \in [0,2\pi)$, whereas SH is solved on the larger domain $x \in [0,8\pi)$ to accommodate multiple Fourier modes within its linearly unstable band. We generate reference solutions using the same pseudo-spectral solver, RK45 integration scheme, and integration tolerances as those employed for the NAD collection. Each equation is discretized on $N_x=100$ spatial points and $N_t=100$ temporal snapshots, with three distinct initial conditions per equation, yielding twelve datasets in total.

The initial conditions are constructed as $u_0=c_0+a,\bar{u}$, where $\bar{u}$ represents a Gaussian pulse, a two-mode sine function, or a low-pass random field constructed from ten Fourier modes with random phases. Each profile is normalized to $[-1,1]$. For AC and ACA, we use $(c_0,a)=(0,0.9)$, ensuring that the initial field lies between the bistable equilibrium states $\pm1$. For BH, we use $(c_0,a)=(0.5,0.5)$, placing the initial field within the interval $[0,1]$. For SH, we use $(c_0,a)=(0,0.5)$ to initialize the field near the homogeneous zero state.

The weak-form construction, the $36$-term library, and the selection hyperparameters in the stability selection method are identical to those in the NAD collection above.

\paragraph{WEB, DAB, and VAN Collections}
\label{app:second_order_setting}

The three second-order collections, WEB, DAB, and VAN, listed in Table~\ref{tab:families}, follow a common experimental setup. Their member equations are selected from a pool of $20$ candidate equations using a fixed random seed of $42$. A single set of governing coefficients is sampled and retained for each equation across its three initial conditions.
All equations are integrated on the periodic spatial domain $x \in [0,20)$ over $t \in [0,5]$, with $N_x=N_t=80$. The initial conditions follow those specified for the corresponding equations in the candidate pool.

Since these equations are second-order in time, the left-hand side of the weak-form regression system is constructed as $\langle \varphi_{tt},u\rangle$. Unlike the adaptive test-function construction used for the first-order collections, the polynomial degree and support dimensions are fixed at $p=4$ and $(2m_x+1)\times(2m_t+1)=17\times21$ grid points, respectively. The weak query points are sampled with stride $(2,2)$ in space and time for both stability selection and coefficient refitting.

We use an additional preprocessing step for noisy observations because the second-order libraries contain nonlinear differential products, such as $u^k u_{xxxx}$, that require pointwise evaluation of derivative factors before weak integration. Spectral differentiation amplifies high-frequency measurement noise, with the noise power associated with a derivative of order $s$ increasing proportionally to $\kappa^{2s}$ at wavenumber $\kappa$.

To mitigate this amplification, we apply a Wiener-type spectral attenuation factor $1-\hat{\eta}/S(\kappa)$ to the spectral derivative factors of order $s\geq1$, where $S(\kappa)$ denotes the power spectrum of the observed field and $\hat{\eta}$ is the estimated noise floor, obtained from the median spectral power of the highest quarter of wavenumbers. Library columns constructed entirely through weak integration by parts are left unchanged.

The same preprocessed weak-form regression systems are supplied to MEDAL, WSINDy, and Ensemble-SINDy to ensure consistent treatment of noisy derivative factors. PDE-FIND instead follows its strong-form derivative estimation procedure on the unfiltered observations, as described in Appendix~\ref{app:baseline_exp_settings}.

\section{Experimental Settings for Baseline Comparisons}
\label{app:baseline_exp_settings}

All methods use the same reference solutions, discretization grids, and noise realizations. Measurement noise is generated from an i.i.d.\ Gaussian distribution with standard deviation $\sigma \in \{0.2,0.5\}\cdot\mathrm{std}(u)$ using a fixed random seed. All methods use the same $36$-term candidate library for each collection. The two weak-form baselines, WSINDy and Ensemble-SINDy, are fitted using the same weak-form regression systems employed for the final coefficient estimation in MEDAL. For NAD and AC, the stability selection stage of MEDAL uses a stride-$(3,3)$ subsample of the weak query points. This experimental setting ensures consistency in the input data and weak-form feature construction while allowing comparison of the different regression strategies.

All methods are executed in separate processes using single-threaded linear algebra, including the stability selection replicates of MEDAL. Wall-clock time and peak process resident set size are measured using the same instrumentation, with memory usage sampled every $20$\,ms.

Forward simulations used to evaluate MRSE are limited to $1.5\times10^5$ right-hand-side evaluations, whereas the reference equations require at most $1.5\times10^4$ evaluations. This additional criterion accounts for discovered equations that produce computationally prohibitive simulations without generating non-finite solutions, for example, due to excessively large coefficients associated with higher-order derivative terms. Simulations exceeding this limit are classified as failed cases and included in $F_n$.

Further specific settings are described in the following paragraphs.

\paragraph{WSINDy~\cite{Messenger:2021:JCP}.}
We employ the MSTLS solver introduced in the original work and evaluate it under two experimental protocols. In the individual protocol, each task is fitted independently, yielding $K$ coefficient vectors. In the pooled protocol, the three weak-form regression systems associated with each equation are stacked vertically and fitted jointly, yielding one coefficient vector per equation. The pooled protocol therefore provides WSINDy with the same experimental observations and equation-level output structure as MEDAL.

Table~\ref{tab:main_results} reports the pooled results, while Appendix~\ref{app:per_task} presents both protocols. In both cases, the sparsity threshold is selected automatically as the smallest minimizer of the loss in equation~(\ref{eq:mstls_loss}) over a grid of $50$ logarithmically spaced values in $[10^{-4},1]$.

\paragraph{Ensemble-SINDy~\cite{Fasel:2022:PRS}.}
We implement Ensemble-SINDy using the \texttt{EnsembleOptimizer} in PySINDy with sequential thresholded least squares (STLSQ), a ridge parameter of $\alpha=10^{-5}$, and column normalization. Each ensemble consists of $50$ models constructed by bootstrap resampling of the weak-form regression rows with replacement, using the same number of rows as the original regression system. The final coefficients are obtained through coefficient-wise median aggregation.

As with WSINDy, Ensemble-SINDy is evaluated under both individual and pooled experimental protocols. In the pooled protocol, bootstrap samples are drawn from the stacked weak-form systems corresponding to the three initial conditions of each equation. Please refer to~\ref{app:esindy_pooling} in the following section for results comparing single and pooled protocols using the same discovery model.

To ensure consistent threshold selection across methods, the STLSQ threshold is selected by minimizing the loss in equation~(\ref{eq:mstls_loss}) over $20$ logarithmically spaced values in $[10^{-4},1]\cdot\|\mathbf{b}\|_2$. The scaling by $\|\mathbf{b}\|_2$ accounts for the unit-norm library columns used by STLSQ. To reduce computational cost, candidate thresholds are initially evaluated using ensembles of $10$ bootstrap models. We then use the selected threshold to construct the final ensemble of $50$ models.

\paragraph{PDE-FIND~\cite{rudy:2017:SciAdv}.}
We employ the authors' reference implementation of PDE-FIND using the same $36$-term candidate library used in other methods. Unlike the weak-form methods, the library terms and the left-hand side ($u_t$ or $u_{tt}$) are evaluated through pointwise numerical differentiation. For clean data, derivatives are approximated using second-order central finite differences. For noisy data, we employ local Chebyshev-polynomial differentiation (\texttt{PolyDiff}) with a window size of $10$ and polynomial degree of $6$, following the recommendations of the original work. We use periodic padding for spatial differentiation to accommodate the periodic, endpoint-free spatial grids.

Sparse regression is performed using STRidge with a ridge parameter of $10^{-5}$ and a maximum of $10$ iterations. The library columns are normalized to unit $\ell_2$ norm before regression, and the estimated coefficients are subsequently transformed back to their original scales.

For consistency with the other baselines, the sparsity tolerance is selected by minimizing the loss in equation~(\ref{eq:mstls_loss}) over $20$ logarithmically spaced values in $[10^{-4},1]\cdot\|\mathbf{b}\|_2$, where $\mathbf{b}$ denotes the numerically differentiated left-hand side.

We use this threshold-selection criterion instead of the default \texttt{TrainSTRidge} procedure, whose $\ell_0$ penalty is scaled by $0.001\,\mathrm{cond}(R)$. The condition number of the pointwise regression matrix reaches $10^9$ for the original library and $5\times10^7$ after column normalization. Preliminary experiments using the default criterion produced one-term models in $132$ of the $189$ tasks, including $49$ of the $63$ clean-data tasks. We therefore adopt the common threshold-selection criterion to reduce the influence of library conditioning on the sparsity penalty and provide a more consistent comparison across methods. PDE-FIND is evaluated under its original per-task protocol throughout this study.

\section{Ablation Studies}

\subsection{Ablation Study on Weak-Form versus Neural-Surrogate Derivatives}
\label{app:siren_ablation}

Weak-form integration and neural-surrogate differentiation provide two alternatives to direct numerical differentiation of observed data. The latter involves fitting a neural surrogate to the observations and computing its derivatives through automatic differentiation, as in DeepMoD~\cite{both:2021:JCP} and PDE-READ~\cite{stephany:2022:NN}. To investigate how feature construction affects equation discovery, we compare these two approaches on the NAD collection while keeping the remaining components of MEDAL unchanged. Both approaches use the same nine datasets (three equations with three initial conditions each), evaluated on clean data and at $20\%$ noise, the same $36$-term candidate library, and identical settings.

For the neural-surrogate approach, we employ a multi-task SIREN~\cite{Sitzmann:2020:NeurlPS} with a shared trunk of width $65$, task-specific heads of dimensions $[65,65,1]$, and $\omega_0=30$. The network is trained on $5{,}000$ collocation points sampled from the $100\times100$ grid of each task using the Adam optimizer for $20{,}000$ steps. The initial learning rate is $5\times10^{-4}$ and is halved every $5{,}000$ steps. After training, we evaluate each library term $\partial_x^q(u^m)$ at all grid points via Taylor-mode automatic differentiation of the trained network, and obtain the left-hand side as $\partial_t\hat{u}$. The stability selection stage uses the same stride-$(3,3)$ subsampling as the weak-form approach.

\begin{table}[h]
\centering
\caption{Comparison of weak-form feature construction and SIREN-based automatic differentiation on the NAD collection. $F_1$ and $E_2$ are group-level averages across the three equations, and TT denotes the total discovery time for the collection.}
\label{tab:siren_ablation}
\begin{tabular}{llccc}
\toprule
Feature construction & Data & $F_1$ & $E_2$ & TT (s) \\
\midrule
Weak form      & Clean       & $\mathbf{1.00}$ & $\mathbf{6\times10^{-9}}$ & $\mathbf{6.2}$ \\
SIREN autodiff & Clean       & $0.83$ & $0.27$ & $1469$ \\
\midrule
Weak form      & $20\%$ noise & $\mathbf{1.00}$ & $\mathbf{0.03}$ & $\mathbf{3.2}$ \\
SIREN autodiff & $20\%$ noise & $0.00$ & $1.04$ & $1496$ \\
\bottomrule
\end{tabular}
\end{table}

On clean data, the neural surrogate achieves a held-out mean squared error (MSE) of $4.3\times10^{-7}$. The Convection and KdV-Burgers equations are recovered with their correct supports and relative coefficient errors of $1.7\%$ and $5.2\%$, respectively. However, accurate reconstruction of the observed fields does not necessarily ensure accurate estimation of their higher-order derivatives. For the Kuramoto-Sivashinsky equation, the surrogate-based approach correctly identifies $uu_x$ and $u_{xx}$ but fails to recover the fourth-order derivative term $u_{xxxx}$, instead selecting three spurious terms, $u_{xxx}$, $(u^2)_{xxx}$, and $u^3u_x$. This results in $F_1=0.5$ and $E_2=0.75$ for this equation. In contrast, the weak-form approach recovers the correct supports of all three equations, with a mean coefficient error of approximately $6\times10^{-9}$.

At $20\%$ noise, the neural-surrogate approach's performance deteriorates substantially. The selection procedure returns empty supports for the Convection and Kuramoto-Sivashinsky equations and identifies only the spurious term $u_x$ for KdV-Burgers, resulting in a mean $F_1$ score of zero. In contrast, the weak-form approach recovers the exact governing supports of all three equations with a mean coefficient error of $E_2=0.03$.

Both approaches are run on a CPU, matching the timings of the baseline comparison in Appendix~\ref{app:baseline_exp_settings}, so the reported costs differ only in the feature-construction step. The neural-surrogate approach requires about $25$ minutes of computation per collection, compared with $3$--$6$ seconds for the weak-form approach. It also has much higher memory requirements, with a peak resident set size of $5.1$\,GB versus $0.5$\,GB for the weak-form approach on clean data. This extra cost comes from training neural networks and evaluating higher-order library terms through automatic differentiation.

These results demonstrate that, under the experimental settings considered in this study, weak-form feature construction provides more accurate and computationally efficient equation discovery than the neural-surrogate alternative, particularly in the presence of noise and higher-order spatial derivatives.

\subsection{Ablation Study on Penalty-Based and Selection-Based Sparse Recovery}
\label{app:penalty_ablation}

The proposed framework identifies the SST/IST decomposition in equation~(\ref{eq:dm_coef_mtx}) through hierarchical support selection and estimates the governing coefficients using unpenalized masked regression in equation~(\ref{eq:sel_loss}). To investigate the effectiveness of this selection strategy, we compare it with a penalty-based multi-task sparse recovery approach based on the dirty model~\cite{Jalali:2010:NIPS}. The penalty-based approach solves the following convex optimization problem for each subsampling replicate and regularization level:
\begin{equation}
    \label{eq:reg_loss2}
    \min_{\Xi_{\text{SST}},\Xi_{\text{IST}}}
    \left\{
    \frac{1}{2}\sum_{k=1}^{K}
    \bigl\|\mathbf{b}^{(k)} -
    \boldsymbol{\Theta}^{(k)}
    (\Xi_{\text{SST}}+\Xi_{\text{IST}})_{:,k}
    \bigr\|_2^2
    + \alpha\|\Xi_{\text{SST}}\|_{2,1}
    + \beta\|\Xi_{\text{IST}}\|_1
    \right\}.
\end{equation}
\noindent The $\ell_{2,1}$ penalty promotes row sparsity in $\Xi_{\text{SST}}$, providing candidate shared terms, while the $\ell_1$ penalty promotes element-wise sparsity in $\Xi_{\text{IST}}$ to accommodate task-specific terms.

Following the adaptive group Lasso strategy of~\cite{Tod:2021:NeurlPS}, the library columns are rescaled using adaptive weights $w_j=(\|\hat{\Xi}^{\text{Ridge}}_{j,:}\|_2+\epsilon)^\gamma$, with $\gamma=2$. The weights are normalized to a unit median and clipped to the interval $[1/50,50]$ to limit excessive variation in the effective regularization across library terms. The Stability selection discussed in~\ref{app:stability_selection} is performed over a grid of regularization parameters $\alpha$, with $\beta=0.4\,\alpha$.

The candidate SST set is subsequently refined through a group-level ridge regression criterion. A candidate shared term is retained as SST only if its coefficient norm in every group is at least $5\%$ of its maximum norm across groups. Otherwise, it is assigned to the IST sets of the groups satisfying this criterion. All other settings are the same, allowing us to investigate the influence of their respective sparse recovery strategies.

Table~\ref{tab:ablation} compares penalty-based and selection-based sparse recovery on the NAD, DAB, WEB, and VAN collections using clean data and data with $20\%$ noise.
The reported results are the mean and standard deviation over three repeated runs. The selection-based approach uses fixed random seeds throughout the procedure and consequently produces identical support recovery results across repeated runs. The penalty-based approach varies by up to $0.02$ in the $F_1$ score due to its stochastic subsampling procedure.

The selection-based approach achieves higher group-level $F_1$ scores across all evaluated collections and noise settings, except for clean NAD, where both approaches recover the exact governing supports. The largest improvement is observed on NAD at $20\%$ noise, where the mean $F_1$ increases from $0.50\pm0.02$ to $1.00$. The selection-based approach also substantially reduces computational cost, achieving speedups of approximately $7$--$21$ times on clean data and $7$--$39$ times at $20\%$ noise. This reduction is primarily attributed to replacing repeated multi-task penalized optimization with smaller thresholded least-squares problems.

The types of support recovery errors differ between the two approaches and across noise levels. On clean data, the errors of the penalty-based approach predominantly arise from the inclusion of spurious terms. Across NAD, DAB, WEB, and VAN, the penalty-based approach identifies $0$, $4$--$5$, $7$, and $7$ additional terms per run, respectively, compared with $0$, $0$, $4$, and $0$ for the selection-based approach. These observations are consistent with the challenges of sparse recovery in libraries containing strongly correlated candidate terms.

At $20\%$ noise, the penalty-based approach also fails to recover several genuine governing terms. In particular, for NAD, the shared nonlinear advection term $uu_x$ is omitted from all three equations, and the fourth-order derivative term $u_{xxxx}$ is omitted from the Kuramoto-Sivashinsky equation. Instead, spurious linear derivative terms are selected, including $u_x$ and $u_{xxx}$. In contrast, the selection-based approach recovers the exact governing supports of all three equations.

These results highlight the advantages of hierarchical support selection over the tested penalty-based formulation. By separating support identification from coefficient estimation, avoiding regularization-induced shrinkage, and accounting for the relative contributions of candidate terms during the MSTLS iterations, the selection-based approach reduces the risk of discarding genuine terms with small coefficients or favoring spurious terms with large coefficients. This leads to improved structural recovery and reduced computational cost in collective equation discovery.

\begin{table}[htb]
\centering
\scriptsize
\renewcommand{\arraystretch}{0.95}
\setlength{\tabcolsep}{5pt}
\caption{Comparison of penalty-based and selection-based sparse recovery using the same model settings. Support recovery $F_1$ is reported for clean data and $20\%$ noise. Results are reported as mean $\pm$ standard deviation over all runs.}
\label{tab:ablation}
\begin{tabular*}{\linewidth}{@{\extracolsep{\fill}} l cc cc cc @{}}
\toprule
& \multicolumn{2}{c}{$F_1$ (clean)}
& \multicolumn{2}{c}{$F_1$ ($20\%$ noise)}
& \multicolumn{2}{c}{Fit time (s)} \\
\cmidrule(lr){2-3}\cmidrule(lr){4-5}\cmidrule(lr){6-7}
\textbf{Collection} & Penalty & Selection & Penalty & Selection & Penalty & Selection \\
\midrule
NAD & $1.00 {\scriptstyle \pm 0.00}$ & $1.00 {\scriptstyle \pm 0.00}$ & $0.50 {\scriptstyle \pm 0.02}$ & $\mathbf{1.00} {\scriptstyle \pm 0.00}$ & $21.4 {\scriptstyle \pm 1.9}$ & $\mathbf{3.0} {\scriptstyle \pm 0.1}$ \\
DAB & $0.77 {\scriptstyle \pm 0.01}$ & $\mathbf{0.95} {\scriptstyle \pm 0.00}$ & $0.66 {\scriptstyle \pm 0.01}$ & $\mathbf{0.75} {\scriptstyle \pm 0.00}$ & $49.5 {\scriptstyle \pm 1.1}$ & $\mathbf{3.7} {\scriptstyle \pm 0.1}$ \\
WEB & $0.69 {\scriptstyle \pm 0.02}$ & $\mathbf{0.73} {\scriptstyle \pm 0.00}$ & $0.75 {\scriptstyle \pm 0.00}$ & $\mathbf{0.79} {\scriptstyle \pm 0.00}$ & $81.8 {\scriptstyle \pm 0.5}$ & $\mathbf{4.1} {\scriptstyle \pm 0.0}$ \\
VAN & $0.82 {\scriptstyle \pm 0.00}$ & $\mathbf{1.00} {\scriptstyle \pm 0.00}$ & $0.50 {\scriptstyle \pm 0.00}$ & $\mathbf{0.55} {\scriptstyle \pm 0.00}$ & $93.9 {\scriptstyle \pm 0.5}$ & $\mathbf{4.4} {\scriptstyle \pm 0.2}$ \\
\bottomrule
\end{tabular*}
\end{table}

\subsection{Ablation Study on Single vs Pooled Experiment setting in Ensemble-SINDy}
\label{app:esindy_pooling}

Table~\ref{tab:main_results} reports Ensemble-SINDy results under the pooled protocol, whereas its original protocol fits each experiment independently (Appendix~\ref{app:baseline_exp_settings}). Table~\ref{tab:esindy_pooling} compares these two protocols across the five collections, with detailed per-task results provided in Tables~\ref{tab:per_task_clean}--\ref{tab:per_task_n50}. In the single-task protocol, Ensemble-SINDy performs an independent bagged STLSQ fit for each initial condition, yielding three coefficient vectors per equation. In the pooled protocol, the three weak-form regression systems associated with each equation are stacked and fitted jointly, yielding a single coefficient vector. Both protocols employ the same settings for fair evaluation.

Pooling reduces the number of failed forward simulations in twelve of the fifteen collection and noise settings. The only exception is WEB on clean data, where the single-task protocol produces no failed simulations, compared with one for the pooled protocol. Under noisy conditions, pooling reduces $F_n$ across all five collections. Across the $63$ tasks, the number of failures decreases from $38$ to $10$ at $20\%$ noise and from $57$ to $34$ at $50\%$ noise. Overall, pooling reduces the number of failed forward simulations from $97$ to $45$ across the $189$ test cases.

Pooling improves structural recovery in twelve of the fifteen settings and reduces the coefficient error $E_2$ in all fifteen. Averaged across the five collections, the mean $F_1$ score increases from $0.846$ to $0.912$ on clean data, from $0.238$ to $0.421$ at $20\%$ noise, and from $0.160$ to $0.241$ at $50\%$ noise. On clean data, pooling enables exact support recovery on NAD and VAN, for which the single-task protocol achieves $F_1$ scores of $0.907$ and $0.925$, respectively. Coefficient accuracy also improves substantially under noisy conditions. For example, $E_2$ decreases from $2.8\times10^{5}$ to $93$ on AC at $20\%$ noise and from $158$ to $1.9$ on DAB at $50\%$ noise.

The exceptions in structural recovery occur on clean WEB and noisy NAD. For clean WEB, the $F_1$ score decreases slightly from $0.742$ to $0.728$, although $E_2$ is reduced by a factor of approximately $1.8$. For NAD, the $F_1$ score decreases from $0.134$ to $0.111$ at $20\%$ noise and from $0.148$ to $0.074$ at $50\%$ noise. Despite the poor structural recovery of both protocols in these settings, pooling reduces the number of failed simulations from $8$ to $2$ and from $9$ to $7$, respectively, while reducing $E_2$ by factors of approximately $200$ and $15$.

The MRSE should be interpreted jointly with $F_n$. For example, on VAN at $20\%$ noise, the single-task protocol achieves a lower MRSE than the pooled protocol ($0.336$ versus $0.392$). However, these errors are averaged over only $7$ successful simulations for the single-task protocol, compared with $12$ for the pooled protocol, limiting their direct comparability.

These results motivate the use of pooled Ensemble-SINDy as the baseline in Table~\ref{tab:main_results}. Nevertheless, pooling multiple initial conditions alone does not eliminate the performance differences between the discovery methods. At $20\%$ noise, pooled Ensemble-SINDy achieves a mean $F_1$ score of $0.421$, compared with $0.689$ for pooled WSINDy and $0.759$ for MEDAL. Since all three methods use the same pooled observations for each equation, these differences reflect their respective sparse recovery strategies rather than differences in the amount of available experimental data.

\begin{table}[htb]
\centering
\scriptsize
\renewcommand{\arraystretch}{0.95}
\setlength{\tabcolsep}{1.5pt}
\caption{Ablation: Ensemble-SINDy in its original single-task protocol (one fit per task) versus the pooled protocol of Table~\ref{tab:main_results} (one fit per equation on its three stacked tasks), using the same data, library, and threshold-selection rule. For each collection and noise setting, \textbf{bold} marks the lowest $F_n$ and, among the protocols that achieve it, the best $F_1$, $E_2$, and MRSE. MRSE is computed only over non-failed cases and should be read together with $F_n$.
}
\label{tab:esindy_pooling}
\begin{tabular}{@{}lcccc cccc cccc@{}}
\toprule
& \multicolumn{4}{c}{\textbf{Clean}} & \multicolumn{4}{c}{\textbf{20\% noise}} & \multicolumn{4}{c}{\textbf{50\% noise}} \\
\cmidrule(lr){2-5}\cmidrule(lr){6-9}\cmidrule(lr){10-13}
\textbf{E-SINDy} & $F_1\!\uparrow$ & $E_2\!\downarrow$ & MRSE$\downarrow$ & $F_n\!\downarrow$ & $F_1\!\uparrow$ & $E_2\!\downarrow$ & MRSE$\downarrow$ & $F_n\!\downarrow$ & $F_1\!\uparrow$ & $E_2\!\downarrow$ & MRSE$\downarrow$ & $F_n\!\downarrow$ \\
\midrule
\multicolumn{13}{@{}l}{\textit{NAD}} \\
single exp.  & 0.907 & 2.549 & 0.006${\scriptstyle\pm0.017}$ & 1 & 0.134 & 2020.610 & 0.653${\scriptstyle\pm0.000}$ & 8 & 0.148 & 7458.206 & all failed & 9 \\
pooled       & \textbf{1.000} & $\mathbf{6.0\times10^{-9}}$ & $\mathbf{2.3\times10^{-7}}$ & \textbf{0} & \textbf{0.111} & \textbf{10.105} & \textbf{0.194${\scriptstyle\pm0.097}$} & \textbf{2} & \textbf{0.074} & \textbf{499.294} & \textbf{0.558${\scriptstyle\pm0.022}$} & \textbf{7} \\
\midrule
\multicolumn{13}{@{}l}{\textit{AC}} \\
single exp.  & 0.717 & 0.604 & 0.041${\scriptstyle\pm0.073}$ & 1 & 0.231 & $2.8\times10^{5}$ & 0.274${\scriptstyle\pm0.062}$ & 9 & 0.212 & $2.6\times10^{4}$ & all failed & 12 \\
pooled       & \textbf{0.882} & \textbf{0.296} & \textbf{0.025${\scriptstyle\pm0.072}$} & \textbf{0} & \textbf{0.476} & \textbf{92.985} & \textbf{0.149${\scriptstyle\pm0.162}$} & \textbf{3} & \textbf{0.395} & \textbf{199.773} & \textbf{0.184${\scriptstyle\pm0.149}$} & \textbf{6} \\
\midrule
\multicolumn{13}{@{}l}{\textit{DAB}} \\
single exp.  & 0.939 & 0.023 & \textbf{0.015${\scriptstyle\pm0.013}$} & \textbf{0} & 0.283 & 57.817 & 0.597${\scriptstyle\pm0.264}$ & 5 & 0.113 & 158.054 & 0.656${\scriptstyle\pm0.000}$ & 11 \\
pooled       & \textbf{0.950} & \textbf{0.014} & 0.021${\scriptstyle\pm0.031}$ & \textbf{0} & \textbf{0.635} & \textbf{0.405} & \textbf{0.242${\scriptstyle\pm0.159}$} & \textbf{0} & \textbf{0.303} & \textbf{1.879} & \textbf{0.556${\scriptstyle\pm0.251}$} & \textbf{3} \\
\midrule
\multicolumn{13}{@{}l}{\textit{WEB}} \\
single exp.  & \textbf{0.742} & \textbf{0.352} & \textbf{0.070${\scriptstyle\pm0.106}$} & \textbf{0} & 0.316 & 175.706 & 0.329${\scriptstyle\pm0.261}$ & 8 & 0.227 & 233.059 & 0.448${\scriptstyle\pm0.285}$ & 12 \\
pooled       & 0.728 & 0.199 & 0.066${\scriptstyle\pm0.129}$ & 1 & \textbf{0.479} & \textbf{24.666} & \textbf{0.234${\scriptstyle\pm0.190}$} & \textbf{2} & \textbf{0.267} & \textbf{3.558} & \textbf{0.615${\scriptstyle\pm0.171}$} & \textbf{10} \\
\midrule
\multicolumn{13}{@{}l}{\textit{VAN}} \\
single exp.  & 0.925 & 0.148 & 0.025${\scriptstyle\pm0.040}$ & \textbf{0} & 0.224 & 19.337 & 0.336${\scriptstyle\pm0.210}$ & 8 & 0.102 & 78.518 & 0.543${\scriptstyle\pm0.209}$ & 13 \\
pooled       & \textbf{1.000} & \textbf{0.009} & \textbf{0.007${\scriptstyle\pm0.003}$} & \textbf{0} & \textbf{0.402} & \textbf{1.704} & \textbf{0.392${\scriptstyle\pm0.197}$} & \textbf{3} & \textbf{0.167} & \textbf{2.549} & \textbf{0.311${\scriptstyle\pm0.085}$} & \textbf{8} \\
\bottomrule
\end{tabular}
\end{table}

\section{Stability Paths of the PDE Collections}
\label{app:stability_paths}

\begin{figure}[p]
    \centering
    \begin{tabular}{@{}>{\centering\arraybackslash}p{\textwidth}@{}}
        \includegraphics[width=\textwidth,height=0.15\textheight,keepaspectratio]{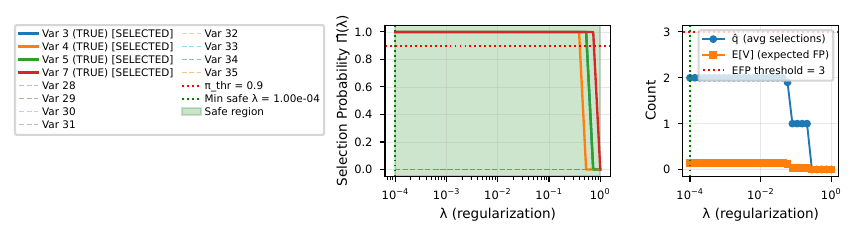} \\
        {\footnotesize (a) NAD collection (three members, true SST $\{u_{xx},\, uu_x\}$)} \\[1pt]
        \includegraphics[width=\textwidth,height=0.15\textheight,keepaspectratio]{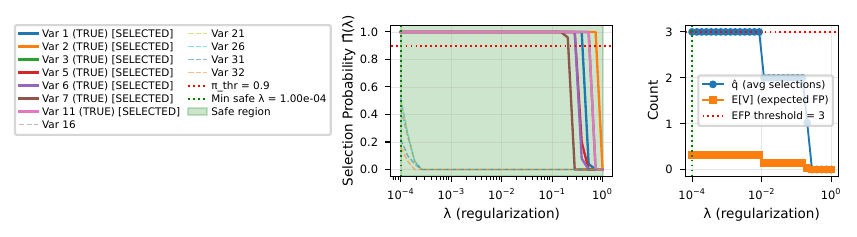} \\
        {\footnotesize (b) AC collection (four members, true SST $\{u_{xx},\, u,\, u^3\}$)} \\[1pt]
        \includegraphics[width=\textwidth,height=0.15\textheight,keepaspectratio]{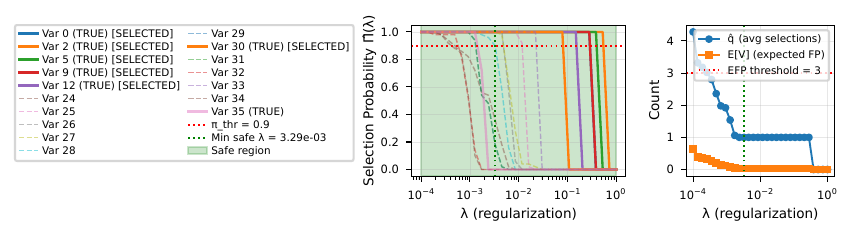} \\
        {\footnotesize (c) DAB collection (four members, true SST $\{u_{xx}\}$)} \\[1pt]
        \includegraphics[width=\textwidth,height=0.15\textheight,keepaspectratio]{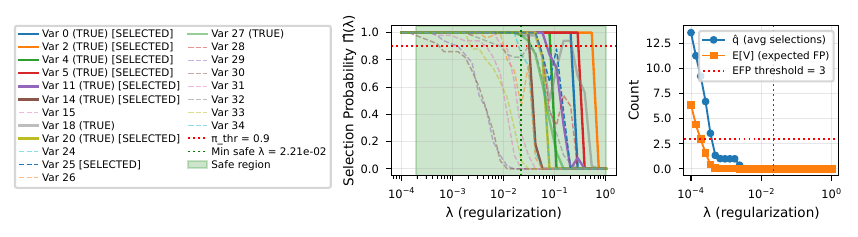} \\
        {\footnotesize (d) WEB collection (five members, empty true SST)} \\[1pt]
        \includegraphics[width=\textwidth,height=0.15\textheight,keepaspectratio]{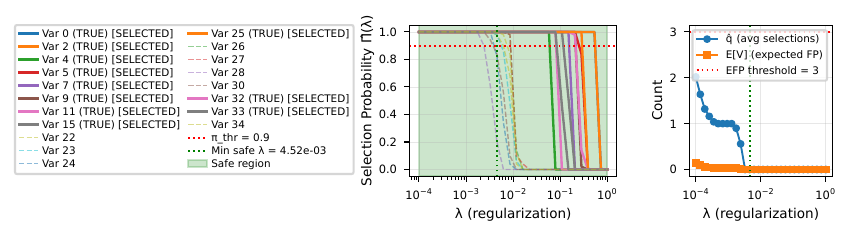} \\
        {\footnotesize (e) VAN collection (five members, empty true SST)} \\[1pt]
    \end{tabular}
    \caption{Stability selection diagnostics for the five collections on clean data. The left panels show term inclusion probabilities over the MSTLS threshold grid, and the right panels show the corresponding EFP diagnostics. The shaded regions indicate threshold values satisfying the EFP criterion.}
    \label{fig:stability_clean}
\end{figure}

\begin{figure}[p]
    \centering
    \begin{tabular}{@{}>{\centering\arraybackslash}p{\textwidth}@{}}
        \includegraphics[width=\textwidth,height=0.15\textheight,keepaspectratio]{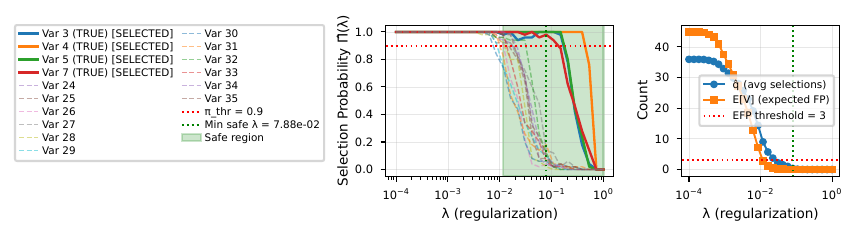} \\
        {\footnotesize (a) NAD collection (true SST $\{u_{xx},\, uu_x\}$)} \\[1pt]
        \includegraphics[width=\textwidth,height=0.15\textheight,keepaspectratio]{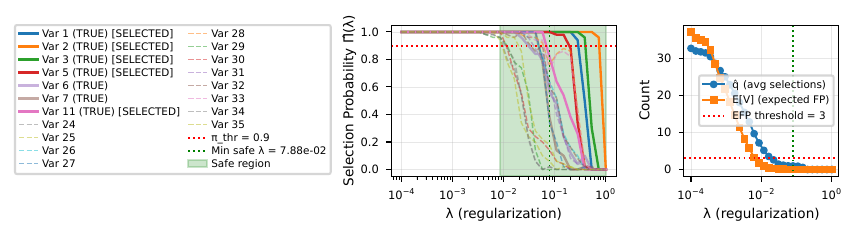} \\
        {\footnotesize (b) AC collection (true SST $\{u_{xx},\, u,\, u^3\}$)} \\[1pt]
        \includegraphics[width=\textwidth,height=0.15\textheight,keepaspectratio]{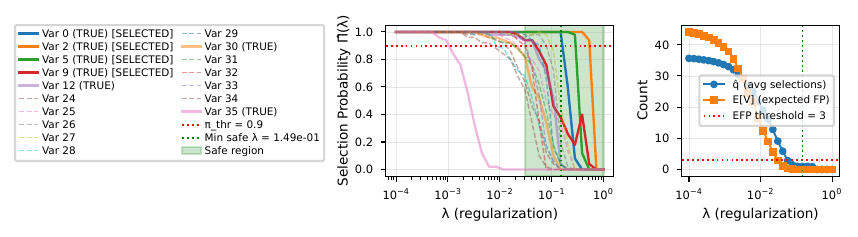} \\
        {\footnotesize (c) DAB collection (true SST $\{u_{xx}\}$)} \\[1pt]
        \includegraphics[width=\textwidth,height=0.15\textheight,keepaspectratio]{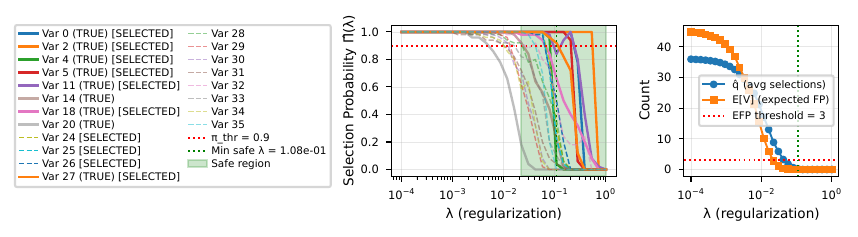} \\
        {\footnotesize (d) WEB collection (empty true SST)} \\[1pt]
        \includegraphics[width=\textwidth,height=0.15\textheight,keepaspectratio]{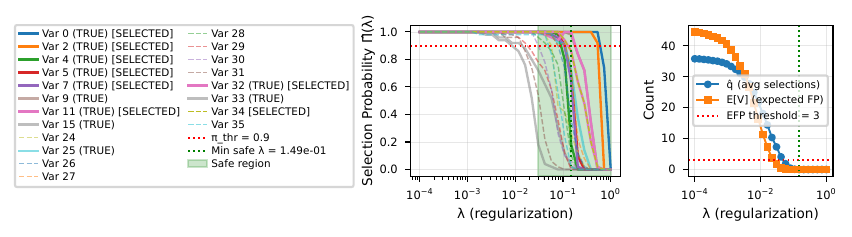} \\
        {\footnotesize (e) VAN collection (empty true SST)} \\[1pt]
    \end{tabular}
    \caption{Stability selection diagnostics for the five collections at $20\%$ noise, following the same panel conventions as Figure~\ref{fig:stability_clean}.}
    \label{fig:stability_noisy}
\end{figure}

This appendix presents the stability selection diagnostics for the five PDE collections (NAD, AC, DAB, WEB, and VAN) on clean data (Figure~\ref{fig:stability_clean}) and at $20\%$ noise (Figure~\ref{fig:stability_noisy}). Rows (a)--(b) of each figure correspond to the first-order-in-time collections ($u_t$), while rows (c)--(e) correspond to the second-order-in-time collections ($u_{tt}$), which employ the weak-form settings described in Appendix~\ref{app:second_order_setting}.

Each row contains two panels corresponding to one collection at a given noise level. The left panel presents the empirical inclusion probabilities $\hat{\Pi}(\lambda)$ of equation~(\ref{eq:pi}) over the MSTLS threshold grid $\Lambda$ for the twelve library terms with the highest inclusion probabilities, together with all true governing terms. Solid lines represent terms present in at least one equation of the collection, while dashed lines represent spurious candidate terms. Terms retained in the final structural masks are indicated by [SELECTED] in the legend. Column indices refer to the corresponding $36$-term candidate library.

The red dotted line indicates the SST inclusion threshold $\pi_{\text{thr}}=0.9$ of equation~(\ref{eq:mask}). The green dotted line indicates the smallest MSTLS threshold satisfying the expected false positive (EFP) criterion, and the shaded region indicates the range of threshold values satisfying this criterion.

The right panel presents the EFP diagnostic described in Appendix~\ref{app:stability_selection}, showing the average number of selected terms $\hat{q}(\lambda)$ and the corresponding bound on the expected number of false positives, $\mathbb{E}[V] \leq \hat{q}^2/((2\pi_{\text{thr}}-1)P)$, together with the prescribed EFP level of $3$. A clear separation between the inclusion probabilities of genuine and spurious terms within the shaded region indicates favorable conditions for reliable structural recovery.

\subsection{Clean Datasets}
\label{app:stability_clean}

On clean data, the stability paths generally exhibit a clear separation between genuine and spurious governing terms. Most true terms maintain inclusion probabilities close to $\hat{\Pi}=1$ over a broad range of MSTLS thresholds, whereas spurious terms exhibit substantially lower inclusion probabilities. The EFP criterion is satisfied over a broad portion of the threshold grid, indicating that structural identification is relatively insensitive to the choice of $\lambda$ in these settings. These observations are consistent with the high support recovery $F_1$ scores reported in Table~\ref{tab:main_results}, particularly for NAD, AC, and VAN.

\subsection{Datasets with $20\%$ Noise}
\label{app:stability_noisy}

At $20\%$ noise, the inclusion probabilities of spurious terms increase at smaller values of $\lambda$, where MSTLS retains a larger fraction of the candidate library. Consequently, the range of threshold values satisfying the EFP criterion becomes narrower, and the separation between genuine and spurious terms becomes less pronounced. Genuine terms whose inclusion probabilities approach the SST threshold $\pi_{\text{thr}}$ within this region may be more difficult to identify as globally shared terms. Depending on their group-level inclusion probabilities and the cross-group evidence criterion, such terms may instead be identified as IST or omitted from the recovered equations. This behavior is particularly evident in the AC collection, as discussed in Section~\ref{sec:results}.

\section{Details of Per-Task Discovery Results}
\label{app:per_task}

Tables~\ref{tab:per_task_clean}, \ref{tab:per_task_n20}, and \ref{tab:per_task_n50} report the discovered equations and corresponding evaluation metrics for all $63$ tasks at each of the three noise levels. These include the simulation error $e_i$, failure indicator, support recovery $F_1$, coefficient error $E_2$, and computational cost, as defined in Section~\ref{sec:evaluation_metrics}. We report both experimental protocols for the weak-form baselines. The single-experiment protocol fits each task independently, whereas the pooled protocol fits one equation using its three initial conditions, as reported in Table~\ref{tab:main_results}.

For the pooled baselines and MEDAL, all tasks within an equation group share the same discovered governing equation, while the simulation error is evaluated separately for each task. The reported computational time (TT) of the pooled baselines is obtained by dividing the equation-level discovery time by the number of initial conditions. For MEDAL, the total collection discovery time is averaged over all tasks in the collection. PDE-FIND and the single-experiment baselines report the computational time of each independent fit. The peak process resident set size (PRSS) is reported once per method run because memory consumption is not additive across tasks.

\begin{figure}[p]
\centering
\includegraphics[width=\textwidth,height=0.86\textheight,keepaspectratio]{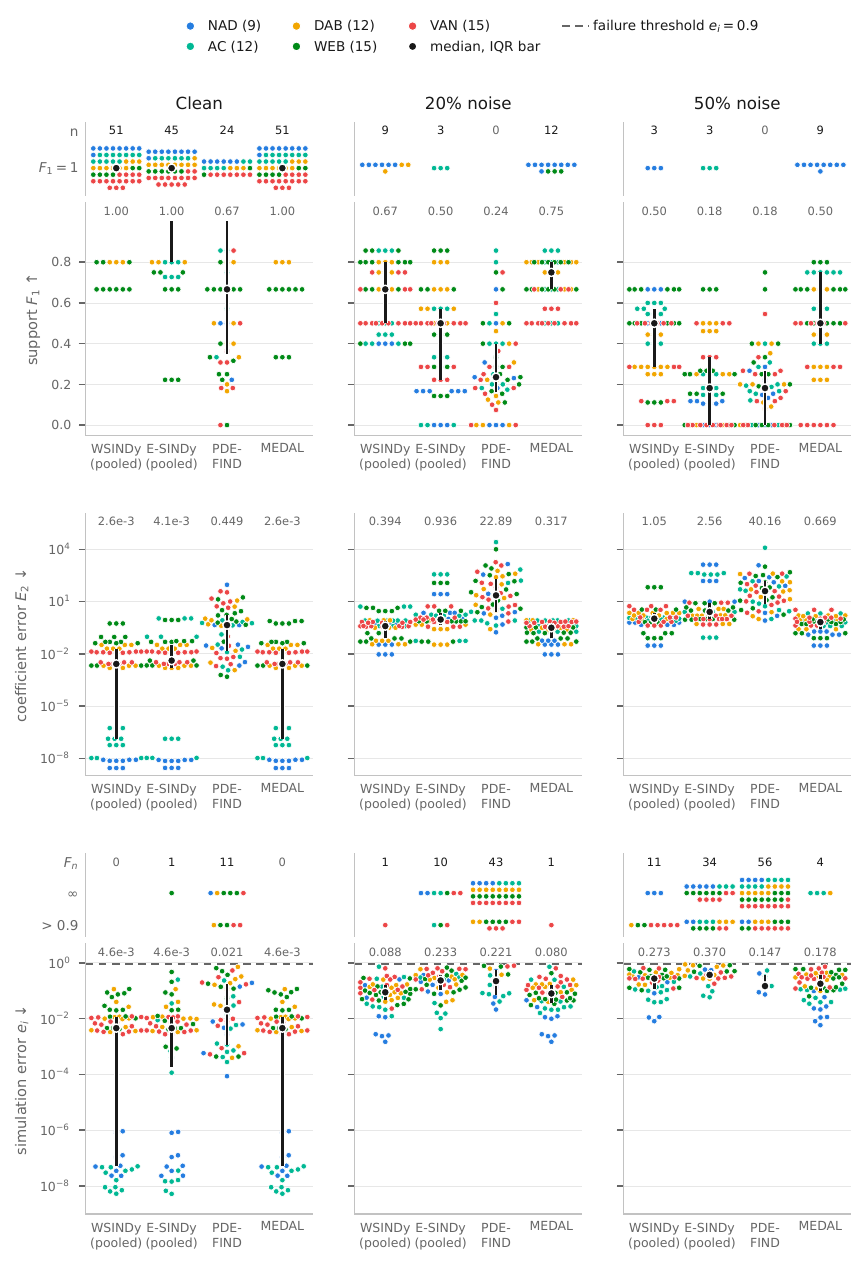}
\caption{Per-task distributions of $F_1$, $E_2$, and simulation error $e_i$ for the results in Table~\ref{tab:main_results}. Each dot represents one experiment, colored by collection. Black dots and bars indicate medians and interquartile ranges. Exact support recoveries ($F_1=1$) and failed simulations ($e_i>0.9$ or $\infty$) are displayed in separate bands and counted by $n$ and $F_n$, respectively. Simulation error statistics exclude failed cases.}
\label{fig:main_results_per_experiment}
\end{figure}

Figure~\ref{fig:main_results_per_experiment} presents the per-task distributions underlying the aggregate results in Table~\ref{tab:main_results} and Figure~\ref{fig:main_results_summary}. For the pooled baselines and MEDAL, the three tasks associated with each equation share the same $F_1$ and $E_2$ values, whereas their simulation errors may differ. On clean data, pooled WSINDy and MEDAL exhibit comparable distributions, with $51$ exact support recoveries and identical median coefficient errors.

Under noisy conditions, the differences between methods become more evident in the distributions of structural and coefficient recovery errors. At $20\%$ noise, MEDAL avoids cases with $F_1<0.5$ or $E_2>1$. At $50\%$ noise, although MEDAL and pooled WSINDy achieve the same median $F_1$ score of $0.50$, MEDAL recovers three times as many exact supports ($9$ versus $3$), achieves a lower median coefficient error ($0.67$ versus $1.05$), and produces fewer failed forward simulations ($4$ versus $11$).

The weakest recovery results of MEDAL at $50\%$ noise are concentrated in a small number of equations. In the AC collection, three failed simulations correspond to the same discovered equation, whose forward integration exceeds the prescribed computational limit. In the VAN collection, MEDAL fails to identify the true governing terms of QCW and KV, resulting in $F_1=0$ for both equations. Pooled WSINDy also fails to recover the governing support of KV. Nevertheless, all six corresponding MEDAL simulations remain below the failure threshold, with $e_i<0.73$. These cases illustrate the importance of evaluating structural recovery, coefficient accuracy, and forward simulation performance jointly when assessing the quality of discovered governing equations.

\clearpage %

{\scriptsize
\setlength{\tabcolsep}{2pt}
\renewcommand{\arraystretch}{1.05}
\begin{longtable}{@{}ll>{\raggedright\arraybackslash}p{4.0cm}|rcrrrr@{}}
\caption{Per-experiment discovery on the clean datasets: initial-condition (IC) type, discovered equation (largest six terms shown; $(+n)$ = further terms), simulation error $e_i$, failure flag $F_n$ ($e_i$ non-finite or $>0.9$), support $F_1$, coefficient error $E_2$, discovery time TT per experiment, and peak process memory PRSS (collected once per method run). Pooled methods share one equation across a group's three ICs; $e_i$ is still evaluated per experiment.}\label{tab:per_task_clean}\\
\toprule
\textbf{Model} & \textbf{IC} & \textbf{Discovered equation} & $e_i$ & $F_n$ & $F_1$ & $E_2$ & \makecell{TT\\(s)} & \makecell{PRSS\\(MB)} \\
\midrule
\endfirsthead
\multicolumn{9}{l}{\scriptsize\emph{(continued)}}\\
\toprule
\textbf{Model} & \textbf{IC} & \textbf{Discovered equation} & $e_i$ & $F_n$ & $F_1$ & $E_2$ & \makecell{TT\\(s)} & \makecell{PRSS\\(MB)} \\
\midrule
\endhead
\bottomrule
\endlastfoot
\multicolumn{9}{c}{\rule{0pt}{2.8ex}\textbf{NAD collection (Clean)}}\\
\midrule\multicolumn{9}{c}{Reference (Convection): $u_t = 1.000\,uu_{x} + 0.100\,u_{xx}$}\\\midrule
WSINDy (single exp.) & Gaussian pulse & $u_t = 1.000\,uu_{x} + 0.100\,u_{xx}$ & 0.000 & 0 & 1.00 & $4.0\times10^{-10}$ & 0.17 & 427 \\
 & two-pulse & $u_t = 1.000\,uu_{x} + 0.100\,u_{xx}$ & 0.000 & 0 & 1.00 & $2.9\times10^{-9}$ &  &  \\
 & multi-mode cosine & $u_t = 1.000\,uu_{x} + 0.100\,u_{xx}$ & 0.000 & 0 & 1.00 & $2.5\times10^{-9}$ &  &  \\
\addlinespace[1pt]
WSINDy (pooled) & Gaussian pulse & $u_t = 1.000\,uu_{x} + 0.100\,u_{xx}$ & 0.000 & 0 & 1.00 & $2.8\times10^{-9}$ & 0.13 & 432 \\
 & two-pulse & $u_t = 1.000\,uu_{x} + 0.100\,u_{xx}$ & 0.000 & 0 & 1.00 & $2.8\times10^{-9}$ &  &  \\
 & multi-mode cosine & $u_t = 1.000\,uu_{x} + 0.100\,u_{xx}$ & 0.000 & 0 & 1.00 & $2.8\times10^{-9}$ &  &  \\
\end{longtable}
}

{\scriptsize
\setlength{\tabcolsep}{2pt}
\renewcommand{\arraystretch}{1.05}
\begin{longtable}{@{}ll>{\raggedright\arraybackslash}p{4.0cm}|rcrrrr@{}}
\caption{Per-experiment discovery on the $20\%$-noise datasets: initial-condition (IC) type, discovered equation (largest six terms shown; $(+n)$ = further terms), simulation error $e_i$, failure flag $F_n$ ($e_i$ non-finite or $>0.9$), support $F_1$, coefficient error $E_2$, discovery time TT per experiment, and peak process memory PRSS (collected once per method run). Pooled methods share one equation across a group's three ICs; $e_i$ is still evaluated per experiment.}\label{tab:per_task_n20}\\
\toprule
\textbf{Model} & \textbf{IC} & \textbf{Discovered equation} & $e_i$ & $F_n$ & $F_1$ & $E_2$ & \makecell{TT\\(s)} & \makecell{PRSS\\(MB)} \\
\midrule
\endfirsthead
\multicolumn{9}{l}{\scriptsize\emph{(continued)}}\\
\toprule
\textbf{Model} & \textbf{IC} & \textbf{Discovered equation} & $e_i$ & $F_n$ & $F_1$ & $E_2$ & \makecell{TT\\(s)} & \makecell{PRSS\\(MB)} \\
\midrule
\endhead
\bottomrule
\endlastfoot
\multicolumn{9}{c}{\rule{0pt}{2.8ex}\textbf{NAD collection (20\% noise)}}\\
\midrule\multicolumn{9}{c}{Reference (Convection): $u_t = 1.000\,uu_{x} + 0.100\,u_{xx}$}\\\midrule
WSINDy (single exp.) & Gaussian pulse & $u_t = 3.424\,u^3u_{x} + 0.108\,u_{x} + 0.095\,u_{xx} - 0.023\,u$ & 0.066 & 0 & 0.33 & 3.551 & 0.16 & 426 \\
 & two-pulse & $u_t = 0.173\,u_{x} + 0.091\,u_{xx} - 0.057\,u - 0.013\,(u^2)_{xxx}$ & 0.084 & 0 & 0.33 & 1.012 &  &  \\
 & multi-mode cosine & $u_t = 0.887\,u_{x} + 0.099\,u_{xx} - 0.097\,(u^2)_{xxx} + 0.094\,u_{xxx} - 0.009\,u_{xxxx} - 0.006\,1$\ (+3) & $\infty$ & 1 & 0.18 & 1.337 &  &  \\
\addlinespace[1pt]
WSINDy (pooled) & Gaussian pulse & $u_t = 1.009\,uu_{x} + 0.100\,u_{xx}$ & 0.003 & 0 & 1.00 & 0.009 & 0.16 & 432 \\
 & two-pulse & $u_t = 1.009\,uu_{x} + 0.100\,u_{xx}$ & 0.002 & 0 & 1.00 & 0.009 &  &  \\
 & multi-mode cosine & $u_t = 1.009\,uu_{x} + 0.100\,u_{xx}$ & 0.003 & 0 & 1.00 & 0.009 &  &  \\
\end{longtable}
}

{\scriptsize
\setlength{\tabcolsep}{2pt}
\renewcommand{\arraystretch}{1.05}
\begin{longtable}{@{}ll>{\raggedright\arraybackslash}p{4.0cm}|rcrrrr@{}}
\caption{Per-experiment discovery on the $50\%$-noise datasets: initial-condition (IC) type, discovered equation (largest six terms shown; $(+n)$ = further terms), simulation error $e_i$, failure flag $F_n$ ($e_i$ non-finite or $>0.9$), support $F_1$, coefficient error $E_2$, discovery time TT per experiment, and peak process memory PRSS (collected once per method run). Pooled methods share one equation across a group's three ICs; $e_i$ is still evaluated per experiment.}\label{tab:per_task_n50}\\
\toprule
\textbf{Model} & \textbf{IC} & \textbf{Discovered equation} & $e_i$ & $F_n$ & $F_1$ & $E_2$ & \makecell{TT\\(s)} & \makecell{PRSS\\(MB)} \\
\midrule
\endfirsthead
\multicolumn{9}{l}{\scriptsize\emph{(continued)}}\\
\toprule
\textbf{Model} & \textbf{IC} & \textbf{Discovered equation} & $e_i$ & $F_n$ & $F_1$ & $E_2$ & \makecell{TT\\(s)} & \makecell{PRSS\\(MB)} \\
\midrule
\endhead
\bottomrule
\endlastfoot
\multicolumn{9}{c}{\rule{0pt}{2.8ex}\textbf{NAD collection (50\% noise)}}\\
\midrule\multicolumn{9}{c}{Reference (Convection): $u_t = 1.000\,uu_{x} + 0.100\,u_{xx}$}\\\midrule
WSINDy (single exp.) & Gaussian pulse & $u_t = 0.274\,u_{x} + 0.115\,u_{xx}$ & 0.094 & 0 & 0.50 & 1.032 & 0.17 & 426 \\
 & two-pulse & $u_t = -2.841\,u^2 + 1.057\,u + 0.191\,u_{x} - 0.169\,(u^2)_{xx} + 0.161\,u_{xx}$ & $\infty$ & 1 & 0.29 & 3.186 &  &  \\
 & multi-mode cosine & $u_t = 0.694\,u_{x} + 0.100\,u_{xx} - 0.033\,u_{xxx} + 0.015\,1$ & 0.070 & 0 & 0.33 & 1.211 &  &  \\
\addlinespace[1pt]
WSINDy (pooled) & Gaussian pulse & $u_t = 0.970\,uu_{x} + 0.103\,u_{xx}$ & 0.011 & 0 & 1.00 & 0.030 & 0.19 & 432 \\
 & two-pulse & $u_t = 0.970\,uu_{x} + 0.103\,u_{xx}$ & 0.011 & 0 & 1.00 & 0.030 &  &  \\
 & multi-mode cosine & $u_t = 0.970\,uu_{x} + 0.103\,u_{xx}$ & 0.008 & 0 & 1.00 & 0.030 &  &  \\
\end{longtable}
}

\end{document}